%% file: main.tex
\ifdefined\deuxcolonnes
  \documentclass[10pt,twocolumn]{article}
\else
  \documentclass[11pt]{article}
\fi

\usepackage[T1]{fontenc}
\usepackage[utf8]{inputenc}
\usepackage{times}
\usepackage{microtype}
\usepackage{graphicx}
\usepackage{booktabs}
\usepackage{array}
\usepackage{amsmath,amssymb}
\usepackage{xcolor}
\usepackage[hidelinks]{hyperref}
\usepackage{caption}
\usepackage[numbers,sort&compress]{natbib}

\ifdefined\deuxcolonnes
  \usepackage[letterpaper,margin=0.85in]{geometry}
  \newenvironment{papertable}{\begin{table*}[t]}{\end{table*}}
  \newenvironment{paperfigure}{\begin{figure*}[t]}{\end{figure*}}
  
  \newcommand{\layoutannexe}{\onecolumn}
\else
  \usepackage[letterpaper,margin=1.25in]{geometry}
  \newenvironment{papertable}{\begin{table}[t]}{\end{table}}
  \newenvironment{paperfigure}{\begin{figure}[t]}{\end{figure}}
  
  \newcommand{\layoutannexe}{}
\fi
\usepackage{fancyhdr}
\usepackage{titlesec}
\titleformat{\section}{\large\bfseries}{\thesection}{0.6em}{}
\titleformat{\subsection}{\normalsize\bfseries}{\thesubsection}{0.5em}{}
\graphicspath{{figures/}}

\newcommand{\lab}[1]{\textsc{#1}}
\newcommand{\acc}{\lab{accurate}}
\newcommand{\dis}{\lab{disinformation}}
\newcommand{\chk}{\lab{checkable}}
\newcommand{\unres}{\lab{unresolved}}
\newcommand{\nochk}{\lab{not\_checkable}}
\newcommand{\sub}{\subseteq}
\newcommand{\tofill}[1]{\textcolor{red}{\textbf{[#1]}}}
\title{%
  \vspace{-3.2em}%
  \noindent\rule{\linewidth}{0.9pt}\\[0.55em]
  \normalfont\Large\scshape
  Abstention-Aware Veracity Annotation of\\
  Multimodal Climate Posts with a Five-Model Jury\\[0.5em]
  \noindent\rule{\linewidth}{0.9pt}%
  \vspace{-0.6em}%
}

\author{
Matteo Pourcine$^{1,2,3}$, Hamed Ghodrati$^{1}$, Rana Farah$^{1}$, 
Nicolas Rutherford $^{4}$ \\[0.3em]
{\small $^{1}$Luqia Technologies, Montréal, Québec, Canada} \\
{\small $^{2}$Université du Québec à Chicoutimi, Chicoutimi, Québec, Canada} \\
{\small $^{3}$Université de technologie de Belfort-Montbéliard, Belfort, France} \\
{\small $^{4}$Université d'Ottawa} \\[0.3em]
{\small\texttt{matteo.pourcine@etu.uqac.ca}} \\ {\small\texttt{\{hamed.ghodrati, rana.farah\}@luqia.ca}}\\{\small\texttt{\ nruth046@uottawa.ca}}
}
\date{}

\begin{document}
\maketitle
\thispagestyle{fancy}

\begin{abstract}
LLM-based veracity labelling often assigns a label to every item, whether or not
the item can be judged. We annotate CliME, 2\,579 multimodal climate-related
posts released without veracity labels, with a jury of five vision-language
models from four pretraining lineages. Annotators state the proposition they
evaluate and may abstain; a post is labelled when at least two decide and a
majority agrees. Under the released guideline, 985 posts (38.2\,\%) are
labelled, abstention is strongly shared across annotators, and pairwise verdict
$\kappa$ ranges from 0.50 to 0.86. Removing any single annotator changes
coverage but reverses no label. Against GPT-4o labels from prior work, the jury
agrees on 91.4\,\% of 257 shared posts; every disagreement that can be located
in GPT-4o's own four-class scheme falls on a post it labels misleading or
unverifiable. A domain expert with access to external sources, blind to the
jury, adjudicated a stratified sample of 79 posts: the expert agrees with the
jury label on 32 of the 44 labelled posts decided ($\kappa = 0.48$) and on 14 of
15 posts decided unanimously by all five annotators, every disagreement is a post
the jury labels accurate and the expert misleading, and on the posts where the
jury and GPT-4o disagree the expert sides with each about equally often. On the
preliminary question of whether a post is checkable, agreement is near chance
under the original guideline ($\kappa = 0.041$ for the most divergent pair), but
a one-dimensional Rasch model with one threshold per annotator fits the
response patterns better than latent-class alternatives: annotators share a
criterion and differ in where they set it. Requiring the annotator to name the
settling record halves the threshold dispersion at a large cost in coverage. We
quantify the effect of wording, persona, decoding parameters, the
model-generated description and annotator choice, and release the dataset,
guidelines and code.
\end{abstract}

\vspace{-0.4em}
\noindent\textbf{\small Keywords:}\ {\small dataset annotation
\textperiodcentered{} annotator abstention \textperiodcentered{}
inter-annotator agreement \textperiodcentered{} LLM-based annotation
\textperiodcentered{} climate misinformation \textperiodcentered{} multimodal
corpora}
\vspace{0.6em}

% ===========================================================================
\section{Introduction}
\label{sec:intro}

Veracity labels for misinformation research are increasingly produced by large
language models (LLMs), for example by querying one model under several
prompts and retaining the majority label \citep{adeli2026multimodal}. When such
protocols do not allow abstention, every item that reaches the agreement
threshold receives a verdict, including items whose content does not permit one. Two
quantities then go unmeasured: the share of items that can be judged from the
available evidence, and whether annotators who disagree differ on the verdict or
on which proposition, if any, is to be judged.

We measure both on CliME \citep{borah2025clime}, a corpus of 2\,579 multimodal
climate-related posts from Twitter and Reddit. CliME was built to evaluate how
language models discuss climate change and carries no veracity labels. We
annotate the full corpus with a jury of five vision-language models (VLMs)
chosen for pretraining-lineage diversity. Annotators may abstain, must first
decide whether the post contains a checkable claim, and must write down the
proposition they evaluate; labels are aggregated by majority among the
annotators that return a verdict. We compare the result with GPT-4o labels
produced for 500 CliME posts in prior work \citep{adeli2026multimodal} under a
protocol without abstention.

Our findings are as follows.
(i)~Only 38.2\,\% of the corpus receives a label, and abstention is shared
across annotators far more than independence would predict: the posts left
unlabelled are largely the same for every annotator (Section~\ref{sec:coverage}).
(ii)~Agreement on the verdict is substantial ($\kappa$ 0.50--0.86), and a
manual check covering all ten annotator pairs indicates that agreeing
annotators judge the same proposition in about nine cases out of ten
(Section~\ref{sec:reliability}).
(iii)~Where the jury and the GPT-4o labels both decide, they largely agree,
and the disagreements are directional: GPT-4o assigns \dis{} where the jury
assigns \acc, rarely the reverse. All of those that can be located fall on
posts that GPT-4o's own four-class scheme labels misleading or unverifiable,
content that GPT-4o's
binary scheme itself does not label consistently, rather than disagreement on
factual claims
(Section~\ref{sec:audit}). A blind adjudication by a domain expert agrees with almost every label the
jury decides unanimously and identifies the jury's main bias:
leniency towards posts that mislead without stating a falsehood
(Section~\ref{sec:human}).
(iv)~Agreement on the checkability field is near chance, but the response
patterns are close to a Guttman scale and are well described by a Rasch model
with one threshold per annotator: the annotators apply one criterion at
different thresholds. A guideline that requires the annotator to name the
settling evidence halves the dispersion of these thresholds, at a large cost in
coverage (Section~\ref{sec:threshold}).
(v)~Among the protocol variables we manipulate, the choice of annotator has the
largest effect on the verdict, followed by the model-generated description
supplied with each post; rewording and persona mainly shift the willingness to decide
(Section~\ref{sec:sensitivity}).

\paragraph{Contributions.}
\begin{enumerate}\setlength{\itemsep}{1pt}
  \item A veracity annotation of all 2\,579 CliME posts: 116\,055 annotations from
  five pinned VLMs under nine conditions, with abstention, written propositions
  and per-annotator detail retained for every post, including unlabelled ones.
  \item A comparison with single-model GPT-4o labels, including a circularity
  control in which GPT-4o is run under our guideline, and a blind adjudication
  of a stratified sample by a domain expert with access to external sources.
  \item A scaling analysis of disagreement on a binary pre-annotation field,
  showing that it follows annotator-specific thresholds on a common latent
  dimension, with an evaluation of three guideline revisions on that basis.
  \item A controlled sensitivity analysis of model-jury labels with respect to
  replay, guideline wording, persona, input description, decoding parameters
  and annotator identity,
  with all significance tests corrected as a single family.
\end{enumerate}

% ===========================================================================
\section{Related Work}
\label{sec:related}

\paragraph{Chance-corrected agreement.}
That high observed agreement can coexist with low $\kappa$ is well documented.
\citet{feinstein1990high} describe two paradoxes, arising from extreme
prevalence and from asymmetric marginals, and \citet{cicchetti1990high} propose
separate indices of positive and negative agreement. \citet{byrt1993bias} introduce the prevalence- and
bias-adjusted $\kappa$ (PABAK) together with prevalence and bias indices, and
\citet{artstein2008survey} review the implications for computational
linguistics. Our checkability data exhibit both paradoxes. \citet{cohen1960coefficient}
already noted that the attainable $\kappa$ is bounded by the marginals; the
ratio $\kappa/\kappa_{\max}$ for a $2 \times 2$ table equals Loevinger's $H$
\citep{loevinger1948technic}. For more than two annotators with missing values,
Krippendorff's $\alpha$ is the standard coefficient \citep{hayes2007answering}.

\paragraph{Rater thresholds and scaling.}
Responses that are nested across raters or items are the object of Guttman
scalogram analysis \citep{guttman1944basis} and of its probabilistic
counterparts, Mokken scaling \citep{loevinger1948technic,mokken1971theory} and
the Rasch model \citep{rasch1960probabilistic}. Latent-trait models of rating
agreement separate a shared latent dimension from rater-specific thresholds
\citep{uebersax1993latent}, whereas latent-class models estimate per-rater error
rates around discrete true labels \citep{dawid1979maximum,hovy2013learning}. We
do not propose a new statistic: we apply these tools to model annotators and
use the comparison between threshold and latent-class models to characterise
disagreement on a binary pre-annotation field.

\paragraph{Disagreement as signal.}
\citet{bayerl2007identifying} apply generalizability theory to manual
annotation and, in the data they re-analyse, attribute the low reliability to
characteristics of the task rather than to idiosyncrasies of individual
annotators. A related line of work
treats disagreement as informative rather than as error
\citep{aroyo2015truth,uma2021learning,plank2022problem}. Our results are
consistent with this view, and we focus on identifying a specific mechanism,
an unspecified decision threshold, from the structure of the agreement table.

\paragraph{Reliability of LLM annotation.}
\citet{tornberg2025prompt} propose a prompt stability score based on
Krippendorff's $\alpha$ across repeated runs and paraphrased prompts.
\citet{sclar2024quantifying} show that formatting choices alone can change
few-shot accuracy by up to 76 points.
\citet{messing2026hidden} decomposes evaluation variance across prompt,
temperature and judge, and shows that naive confidence intervals under-cover.
\citet{baumann2025hacking} report that, across 13 million labels, roughly
31\,\% of tested hypotheses reach incorrect conclusions even with the strongest
models. In these studies, multiple models or prompts are treated as alternative
instruments whose spread is error to be quantified. Here, the annotators jointly
constitute the measurement, and the structure of their disagreement (in
particular, set inclusion between annotators' positive sets) is the object of
analysis. Panels of diverse LLMs have been proposed as evaluators in place of a
single judge \citep{verga2024replacing}; we use such a panel as an annotator and
let its members abstain. \citet{wataoka2024self} document self-preference in LLM
evaluators, which motivates our circularity control.

\paragraph{Guideline refinement.}
\citet{kim2026refining} incorporate and iteratively refine annotation
guidelines in prompts for biomedical named-entity recognition, reporting large
gains from providing a guideline and small gains ($+0.01$--$0.03$ F1) from
refining it. \citet{tornberg2025prompt} recommend sharpening decision criteria
when stability is low. Our guideline revisions test this recommendation in a
setting without a gold standard, and distinguish between adding explanation and
adding an operational requirement.

\paragraph{Verifiability and claim decomposition.}
Claim detection separates factual claims from non-factual sentences and from
check-worthy ones \citep{hassan2017toward}. The CheckThat! lab has addressed
check-worthiness since 2018 \citep{atanasova2018overview}; its 2024 overview lists ``does it contain a
verifiable factual claim?'' among the questions to consider before deciding
check-worthiness \citep{hasanain2024overview}. We treat verifiability as
a label in its own right. Requiring annotators to state the evaluated
proposition is related to claim decomposition for factuality scoring
\citep{min2023factscore}; we use it to make inter-annotator disagreement
interpretable rather than to score generations.

\paragraph{Veracity datasets.}
Evidence-based verification datasets provide a label for claims that cannot be
settled, such as \textsc{not enough info} in FEVER \citep{thorne2018fever} and
CLIMATE-FEVER \citep{diggelmann2020climatefever}, or \textsc{not enough evidence}
and \textsc{conflicting/cherry-picking} in AVeriTeC
\citep{schlichtkrull2023averitec}. Our abstention plays the same role, but our
annotators judge from the post alone, without retrieved evidence. Contrarian
climate claims have a dedicated taxonomy \citep{coan2021computer}, and multimodal
misinformation datasets usually derive labels from the data source or from
synthetic manipulation \citep{nakamura2020fakeddit,luo2021newsclippings}. Our
labels are model judgements on naturally occurring posts. We keep the label name
\dis{} for comparability with the reference labels; it denotes content judged
false or misleading and does not imply intent, which the standard definition of
disinformation requires \citep{wardle2017information}.

% ===========================================================================
\section{Corpus and Reference Labels}
\label{sec:corpus}

\subsection{CliME}

CliME (\emph{Climate Change Multimodal Evaluation}; \citealp{borah2025clime})
is a corpus of 2\,579 climate-related posts collected from Twitter (X) and
Reddit and introduced in April 2025.\footnote{Distributed at
\url{https://huggingface.co/datasets/climedataset/CliME}. We release
annotations, guidelines and code at \ifdefined\finalversion\tofill{repository URL}\else\tofill{anonymised repository URL}\fi; we redistribute
no post text or image.} Each post pairs a short text with an image; the median
text length is 11 words. The corpus was built to over-represent memes and
sceptical content.

CliME was not designed as a misinformation dataset. Its purpose is to evaluate
how large language models engage with climate discourse on social media, which
its authors measure with the Climate Alignment Quotient (CAQ), a score along
five dimensions: articulation, evidence, resonance, transition and specificity.
None of these dimensions concerns the truth of a post, and CliME contains no
veracity labels.

Each record also includes a \emph{description} of the post generated by
Janus-Pro-7B (temperature 0.3). Two human annotators verified whether each
description matches its post (reported Cohen's $\kappa$ of 92.0\,\%); they did
not assess whether
the post or the description is true \citep{borah2025clime}. The description is
therefore a model-generated restatement of the post, not evidence about its
veracity. It is also much longer than the post (median 174 words).

\subsection{GPT-4o reference labels}
\label{sec:prior}

\citet{adeli2026multimodal} evaluate a retrieval-augmented pipeline for
multimodal climate disinformation detection on CliME. To obtain evaluation
labels, they annotated a subset of 1\,200 posts with GPT-4o and retained
evaluation sets of 500 posts in two schemes. The labels were not released as a
dataset; we obtained them from the authors.\ifdefined\finalversion\footnote{One
of the present authors (H.~Ghodrati) is a co-author of
\citet{adeli2026multimodal}.}\fi The binary scheme (\acc{} / \dis)
was obtained with five prompts, four role framings and one based on the
description alone, retaining a label when four of five agreed. It contains 273
\acc{} and 227 \dis{} posts, of which 499 can be matched to CliME identifiers;
we refer to these as the \emph{GPT-4o labels}. The subset was chosen ``to
increase the proportion of underrepresented classes'' and is therefore not a
random sample of the corpus. The labelling relied on the CliME descriptions,
which that work treats as expert-validated, whereas they are model-generated and
were verified only for correspondence with the post.

The same work also provides a four-class scheme (\acc{} / \lab{misleading} /
\lab{false} / \lab{unverifiable}), obtained independently with four prompts and
a 3-of-4 threshold. It assigns \lab{unverifiable} to 119 of 500 posts
(23.8\,\%). Table~\ref{tab:fourclass} cross-tabulates the two schemes on the 433
posts that can be matched by text. Posts labelled \acc{} or \lab{false} in the
four-class scheme map without exception to \acc{} and \dis, respectively. Posts
labelled \lab{unverifiable} are distributed across both binary classes
(56 \acc, 23 \dis), although the binary scheme defines \dis{} as covering
misleading, false and unverifiable content. The GPT-4o labelling thus itself
identifies a substantial share of undecidable posts, which its binary scheme
cannot represent consistently.

\begin{table}[t]\centering\small
\begin{tabular}{@{}l r r r@{}}
\toprule
Four-class label & Posts & $\to$ \acc & $\to$ \dis \\
\midrule
\acc                  & 169 & 169 & 0 \\
\lab{false}           & 36  & 0   & 36 \\
\lab{misleading}      & 149 & 48  & 101 \\
\lab{unverifiable}    & 79  & 56  & 23 \\
\bottomrule
\end{tabular}
\caption{Four-class versus binary labels of \citet{adeli2026multimodal} on the
433 posts matched across the two schemes.}
\label{tab:fourclass}
\end{table}

% ===========================================================================
\section{Annotation Protocol}
\label{sec:protocol}

\subsection{Annotators}

The jury consists of five instruction-tuned VLMs (Table~\ref{tab:jury}).
Annotators were selected for diversity of the underlying language model rather
than for size, since annotators sharing a backbone may agree for reasons
unrelated to the items. One exception is deliberate: J1 and J4 are both from
the Qwen2.5-VL family, at 72B and 32B parameters, which allows a same-lineage
comparison at different scales (Section~\ref{sec:lineage}). The jury began with
three annotators (J1--J3). J4 and J5 were added after the strictness pattern of
Section~\ref{sec:threshold} had been observed on these three, for the reasons
just given; both fit into the same strictness order, with far fewer posts out
of line than independent answers would produce (Appendix~\ref{app:pairs}), so they also replicate the pattern on annotators that
played no part in finding it or in revising the guideline. Every result reported
here uses the five annotators. All models are served locally with vLLM at pinned
commit revisions (Appendix~\ref{app:models}), temperature 0 and a fixed seed.
GPT-4o is run under the same guideline on the 499 reference posts as a
non-voting control (Section~\ref{sec:circularity}); the snapshot used for the
reference labels is not recorded, and we assume \texttt{gpt-4o-2024-05-13}, the
one in service when they were produced.

\begin{table}[t]\centering\small
\setlength{\tabcolsep}{4pt}
\begin{tabular}{@{}l l l@{}}
\toprule
ID & Model & Lineage \\
\midrule
J1 & Qwen2.5-VL-72B-Instruct & Qwen \\
J2 & Llama-4-Scout-17B-16E-Instruct & Llama \\
J3 & Gemma-3-27B-it & Gemma \\
J4 & Qwen2.5-VL-32B-Instruct & Qwen \\
J5 & Mistral-Small-3.2-24B-Instruct & Mistral \\
\midrule
ctrl & GPT-4o (non-voting) & OpenAI \\
\bottomrule
\end{tabular}
\caption{Annotators. Revisions and decoding parameters are given in
Appendix~\ref{app:models}.}
\label{tab:jury}
\end{table}

\subsection{Task and guideline}

Each annotator receives the post text, its image (downscaled to at most
1\,024 pixels per side) and, in most conditions, the CliME description, and
answers in a fixed format. The guideline presents the description as a reading
aid, checked only for whether it matches the post, and tells the annotator to
judge the post wherever the two disagree. Under the released guideline, the
annotator first decides whether the post makes a checkable claim, one that
someone with time and sources could in principle establish as true or false
(\chk: \textsc{yes} / \textsc{no}), and stops there if it does not. Otherwise it
states the central proposition asserted by the post (\textsc{main\_claim}) and
returns \acc, \dis{} or \textsc{insufficient\_knowledge}. v1.2b reverses the
first two steps (Section~\ref{sec:repair}). Annotators have no retrieval tool. We say that
an annotator \emph{decides} a post when it returns \acc{} or \dis; answering
\textsc{no} on \chk, abstaining, or producing an unparsable response all count
as not deciding. The guidelines are reproduced in Appendix~\ref{app:prompts}.

\subsection{Conditions}

The full jury annotates the full corpus under nine conditions
(Table~\ref{tab:conditions}). The rewording, persona and no-description
variants each differ from their reference version in a single element; the
guideline versions themselves differ in several (Section~\ref{sec:repair}).
v1.2a extends v1.1 with scope rules specifying what counts as an assertion
(e.g., rhetorical questions, image-borne claims). v1.2a-p2 expresses the same
content in different wording, with identical inputs, examples, order and role,
and a length within 1\,\%. The persona conditions change only the opening
sentence. v1.2b requires the annotator to name the record that would settle the
claim before judging checkability. The corpus is therefore annotated
$5 \times 9$ times (116\,055 annotations); replays, a decoding control
(Section~\ref{sec:lineage}) and the GPT-4o control add 22\,500, 2\,579 and 499
annotations.

\begin{table}[t]\centering\small
\setlength{\tabcolsep}{3pt}
\begin{tabular}{@{}l l p{0.5\linewidth}@{}}
\toprule
Condition & Version & Change \\
\midrule
\texttt{post\_only}   & v1.0  & v1.1 without description$^\dagger$ \\
\texttt{post\_desc}   & v1.1  & original guideline \\
\texttt{post\_desc\_a}& v1.2a & scope rules (\textbf{released}) \\
\texttt{post\_desc\_a2} & v1.2a-p2 & v1.2a reworded \\
\texttt{\_reviewer}   & v1.2a & persona: factual reviewer \\
\texttt{\_expert}     & v1.2a & persona: climate scientist \\
\texttt{post\_only\_a} & v1.2a & v1.2a without description \\
\texttt{post\_desc\_b} & v1.2b & must name the settling record \\
\texttt{post\_only\_b} & v1.2b & v1.2b without description$^\dagger$ \\
\bottomrule
\end{tabular}
\caption{Annotation conditions, each run by all five annotators on all
2\,579 posts. $^\dagger$Released but not analysed in this paper.}
\label{tab:conditions}
\end{table}

\subsection{Aggregation}

A post receives the label held by the majority of annotators that decide it,
provided at least two decide. Posts with fewer than two deciding annotators, or
with a tie, are \unres; posts for which all five annotators answer \textsc{no} on
\chk{} are \nochk. This rule is deliberately conservative: the 381 posts on
which exactly four annotators find nothing to check remain \unres. We do not
require unanimity or full participation on the verdict, because a participation
requirement would give each annotator a veto. This treats abstention as
ignorable for the verdict, an assumption that does not hold exactly: whether an
annotator abstains depends on the post and, for some annotators, on the verdict
it would otherwise give (Section~\ref{sec:scope}); Section~\ref{sec:tiers}
reports how the labels change when individual annotators are removed. The number of deciding annotators
and the agreement pattern are stored with every record, so that stricter rules
can be applied downstream (Section~\ref{sec:tiers}).

\subsection{Replay floor}
\label{sec:replay}

Greedy decoding is not bit-identical across runs, because batch composition
alters the order of floating-point reductions. We therefore re-ran every
condition for all five annotators on 500 posts drawn at random with a fixed
seed. Under the released condition, each annotator's verdict is reproduced in
98.1\,\% of cases on average (range 97.0--99.4\,\%), while only 54.6\,\% of
responses are identical character for character (Appendix,
Figure~\ref{fig:replay}). At the level of the aggregated label, all 199 posts
labelled in both runs receive the same label; the set of labelled posts changes
by 1.2 percentage points. The replays of J4 and J5 were run after the token cap
was raised (Appendix~\ref{app:models}), which can lower their reproduction rate
slightly. Two further caveats apply. This floor holds prompt,
temperature and annotator fixed and is therefore a lower bound on total
variance \citep{messing2026hidden}. It is also measured per annotator and
condition rather than once, which proves relevant in
Section~\ref{sec:wording}.

\subsection{Statistical analysis}
\label{sec:stats}

Proportions are reported with Wilson 95\,\% intervals, and $\kappa$ with
percentile bootstrap intervals over posts (2\,000 resamples). Paired changes in
whether an annotator decides are tested with exact McNemar tests; nesting is
tested with one-sided Fisher exact tests conditioned on both margins. The 20
hypothesis tests on which a claim of the paper rests are corrected as a single
family with the Holm--Bonferroni procedure at $\alpha = 0.05$
(Appendix~\ref{app:multiplicity}); fifteen survive, and we indicate where a
result does not. Other statistics (the $z$ value of Section~\ref{sec:nesting},
the negative control below, the reference rates of
Section~\ref{sec:circularity} and the human adjudication of
Section~\ref{sec:human}) are descriptive and are not used to support a
claim. Inter-annotator agreement over all five annotators is summarised with
Krippendorff's $\alpha$, which accommodates missing values
\citep{hayes2007answering}.

As a negative control, we applied the same McNemar test to each pass and its
own replay (500 posts), for the 20 annotator--condition cells on which paired
tests are run (released, persona and no-description conditions). None rejects (smallest
$p = 0.125$; largest discordance 3.4\,\%). Replay noise flips decisions in both
directions, so it inflates the discordant counts without creating an
imbalance, which makes the paired tests conservative.

% ===========================================================================
\section{The Released Dataset}
\label{sec:dataset}

\subsection{Coverage and correlated abstention}
\label{sec:coverage}

Table~\ref{tab:labels} gives the label distribution under the released
condition. Of the 2\,579 posts, 985 (38.2\,\%) receive a verdict label; 139 are
decided unanimously by all five annotators. Every post in the GPT-4o labels
carries a verdict; that protocol does not abstain explicitly, although its
4-of-5 threshold leaves posts without a majority unlabelled, at a rate not
reported.

\begin{table}[t]\centering\small
\setlength{\tabcolsep}{5pt}
\begin{tabular}{@{}l r l@{}}
\toprule
Label & Posts & Condition \\
\midrule
\acc    & 553    & $\ge 2$ decide, strict majority \\
\dis    & 432    & $\ge 2$ decide, strict majority \\
\addlinespace[2pt]
\nochk  & 91     & all five: nothing to check \\
\unres  & 1\,397 & fewer than two decide \\
\unres  & 106    & tie among deciders \\
\bottomrule
\end{tabular}
\caption{Released labels (v1.2a). \unres{} denotes the absence of a decision
and should not be treated as a class.}
\label{tab:labels}
\end{table}

Individual decision rates are low and similar for four annotators (24.9--28.2\,\%)
and higher for J4 (56.0\,\%). The annotators also differ in \emph{how} they
decline (Appendix, Figure~\ref{fig:gates}): J1 and J5 most often report that there is
nothing to check (47.6\,\% and 44.1\,\%), whereas J3 treats almost every post as
checkable (96.2\,\%) and then abstains on the verdict (68.0\,\%). Abstentions of
equal frequency can therefore arise at different stages.

Abstention is strongly correlated across annotators. All five fail to decide on
815 posts, whereas independent abstention at the observed per-annotator rates
would produce 337.7, a ratio of 2.41. The ratio is 2.90 under v1.1 and remains
2.13 when the shared model-generated description is removed
(\texttt{post\_only\_a}), which argues against the description being the main
source of shared abstention. We interpret this as evidence that undecidability
is predominantly a property of the posts given the available evidence. Two
qualifications apply. The conclusion is limited to annotation from the post, its
image and the description; a protocol with retrieval would decide more posts.
And part of the shared abstention may have a cause unrelated to content: CliME
carries no dates, so a post about events after the annotators' training cutoffs
is undecidable for all of them, and the two causes cannot be separated here
(Section~\ref{sec:limits}).

\begin{paperfigure}\centering
  \includegraphics[width=\linewidth]{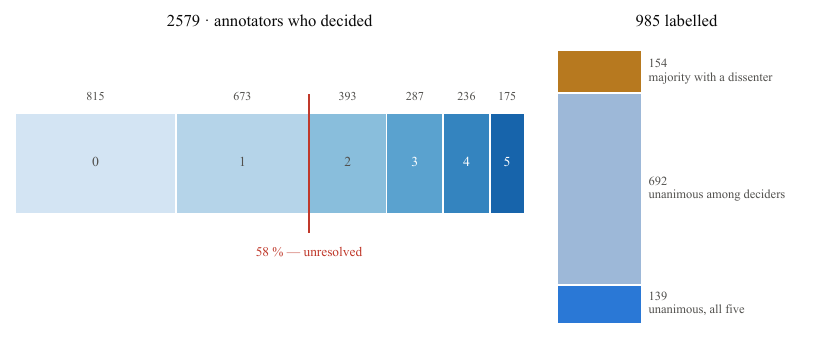}
  \caption{Left: distribution of the number of annotators that decide each post
  (v1.2a); posts with fewer than two are \unres. Right: agreement tiers among
  the 985 labelled posts.}
  \label{fig:funnel}
\end{paperfigure}

\subsection{Reliability of the verdict}
\label{sec:reliability}

Table~\ref{tab:verdict} reports pairwise agreement on the verdict, computed on
the posts both annotators decide. Cohen's $\kappa$ ranges from 0.499 (J2--J4)
to 0.855 (J1--J3), with a median of 0.736. The bootstrap intervals are 0.09 to
0.15 wide, so the top and bottom of the ranking are separated but adjacent pairs
are not. PABAK differs from $\kappa$ by at
most 0.04 for every pair, and bias and prevalence indices are moderate (bias
$\le 0.26$, prevalence $\le 0.42$), so the coefficients are not materially
distorted by marginal imbalance. The lowest value, J2--J4, pairs the annotator
that decides most often with one that decides rarely. Among the 985 labels, 831
(84.4\,\%) are unanimous among the deciding annotators and 154 carry at least one
dissenting verdict (Figure~\ref{fig:funnel}). This share is inflated by the 310
labels resting on two annotators, which are unanimous by construction; among
labels with at least three deciding annotators, 521 of 675 (77.2\,\%) are
unanimous. Over all five annotators, Krippendorff's $\alpha$ on the verdict is
0.68 when non-decisions are treated as missing, and 0.34 when \emph{not
deciding} is treated as a third category, which reflects the disagreement on
whether to decide rather than on the verdict.

\begin{table}[t]\centering\small
\setlength{\tabcolsep}{4pt}
\begin{tabular}{@{}l r r r l r@{}}
\toprule
Pair & $n$ & Agr. & $\kappa$ & 95\,\% CI & PABAK \\
\midrule
J1--J3 & 352 & 92.9 & 0.855 & [0.797, 0.908] & 0.858 \\
J1--J4 & 592 & 91.7 & 0.835 & [0.789, 0.878] & 0.834 \\
J1--J5 & 376 & 89.6 & 0.770 & [0.701, 0.833] & 0.793 \\
J2--J5 & 363 & 90.4 & 0.767 & [0.691, 0.836] & 0.807 \\
J1--J2 & 360 & 87.5 & 0.736 & [0.666, 0.806] & 0.750 \\
J3--J5 & 337 & 86.6 & 0.735 & [0.659, 0.799] & 0.733 \\
J3--J4 & 558 & 85.5 & 0.688 & [0.624, 0.748] & 0.710 \\
J2--J3 & 383 & 84.1 & 0.680 & [0.608, 0.749] & 0.681 \\
J4--J5 & 557 & 79.9 & 0.587 & [0.518, 0.650] & 0.598 \\
J2--J4 & 542 & 74.0 & 0.499 & [0.432, 0.561] & 0.480 \\
\bottomrule
\end{tabular}
\caption{Pairwise verdict agreement (v1.2a) on posts decided by both
annotators. Agr.: raw agreement (\%). CI: percentile bootstrap over posts.}
\label{tab:verdict}
\end{table}

Agreement on the verdict contrasts with agreement on the \chk{} field, which
ranges from 0.08 to 0.67 for the same pairs under the same condition
(Figure~\ref{fig:reliability}). The annotators thus disagree mainly on which
posts to judge, and substantially less on the judgement itself. For this reason
the verdict is released as a label, while \chk{} is released only as
per-annotator detail (Section~\ref{sec:threshold}). As in any agreement study
without reference labels, these coefficients measure convergence, not
correctness \citep{tornberg2025prompt}; annotators sharing a systematic error
would agree while being wrong. Section~\ref{sec:human} checks the labels
against a human expert on a stratified sample.

\begin{paperfigure}\centering
  \includegraphics[width=\linewidth]{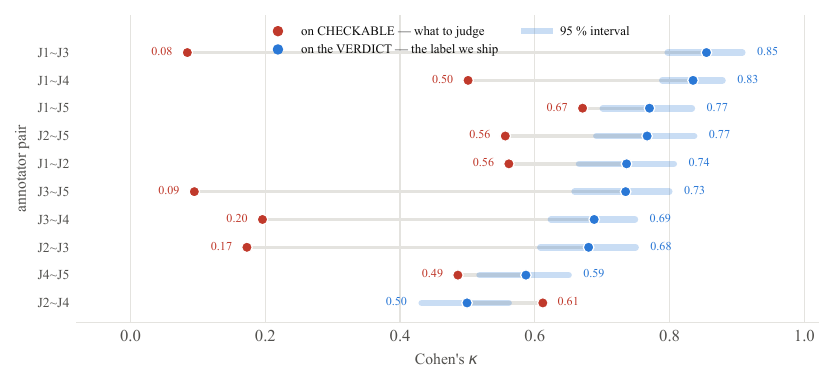}
  \caption{Pairwise Cohen's $\kappa$ on \chk{} (red) and on the verdict (blue)
  under v1.2a. Verdict $\kappa$ is computed on posts decided by both
  annotators; shaded bars are 95\,\% bootstrap intervals.}
  \label{fig:reliability}
\end{paperfigure}

\paragraph{Do agreeing annotators judge the same proposition?}
Verdict agreement is meaningful only if both annotators evaluate the same
proposition, which the written propositions allow us to check. Under TF-IDF
cosine similarity, pairs that agree on the verdict have a median similarity of 0.61
($n = 3\,787$ pairs), against 0.39 for pairs that disagree ($n = 633$;
Appendix, Figure~\ref{fig:propositions}). Since lexical similarity underestimates
paraphrase, we also read stratified samples of agreeing pairs, over-sampling
the low-similarity stratum, and classified each pair as the same proposition,
the same topic at a different level of specificity, or materially different
propositions. A first reading covered the 964 agreeing pairs among J1--J3 (50
pairs read) and a second the 2\,823 pairs involving J4 or J5 (75 pairs read), on
the same strata; each was made by a single human reader. Reweighting each
stratum by its size, 2.3\,\% of the J1--J3 pairs and 11.3\,\% of the pairs
involving J4 or J5 judge materially different propositions, 9.0\,\% over all
ten pairs. Materially different does not mean unrelated: the two propositions
usually concern the same subject, as when one annotator judges a specific figure
in the post and the other the trend it illustrates, or when each singles out a
different statement of the same post as the central one. The two verdicts then
do not bear on the same statement, so verdict agreement overstates agreement on
any single claim. These cases concentrate in the least similar stratum (14 of
the 18 in the second reading). The second reading also classifies far more pairs
as differing in specificity (23.1\,\% against 3.1\,\%), so part of the gap
between the two readings may come from the reading rather than from the pairs.
The samples and their labels are released.

\subsection{Aggregation tiers and selection}
\label{sec:tiers}

Of the 985 labels, 310 rest on exactly two deciding annotators, 287 on three,
213 on four and 175 on five. Stricter aggregation rules reduce the labelled set
to 675 (at least three decide), 388 (at least four) or 175 (all five).

\paragraph{Dependence on individual annotators.}
J4, which decides most often, takes part in 904 of the 985 labels and in 255 of
the 310 two-annotator labels. Removing any single annotator and re-aggregating
the other four never reverses a label: among posts labelled with and without
the removed annotator, 0 verdicts change. What changes is coverage. Removing J4
reduces the labelled set to 706 posts; removing any other annotator leaves
867--898. The labels are therefore robust to jury composition in direction but
not in extent, and the two-annotator tier depends largely on J4.

\paragraph{Choice of the minimum.}
We retain the two-annotator minimum because a participation requirement lets the
most reluctant annotator veto a label, and the agreement tier of each label is
released so that stricter rules remain available. As a descriptive check against
an external labelling, labels resting on two annotators agree with the GPT-4o
labels no less than those resting on three or four (Table~\ref{tab:tiers}); this
check is not independent evidence of correctness, since Section~\ref{sec:audit}
questions those labels. Stricter rules also select the posts on which both
labellings already agree: the five-annotator tier agrees with the GPT-4o labels
on 61 of 62 posts (98.4\,\%), against 174 of 195 (89.2\,\%) for the other tiers
(one-sided Fisher $p = 0.016$, not significant after correction), and 21 of the
22 contested posts of Section~\ref{sec:audit} lie outside it.

\begin{table}[t]\centering\small
\setlength{\tabcolsep}{5pt}
\begin{tabular}{@{}c r r l@{}}
\toprule
Deciding & Agree/$n$ & \% & 95\,\% CI \\
\midrule
2 & 59/63 & 93.7 & [84.8, 97.5] \\
3 & 57/66 & 86.4 & [76.1, 92.7] \\
4 & 58/66 & 87.9 & [77.9, 93.7] \\
5 & 61/62 & 98.4 & [91.4, 99.7] \\
\bottomrule
\end{tabular}
\caption{Agreement with the GPT-4o labels by number of deciding annotators,
on the 257 posts labelled by both.}
\label{tab:tiers}
\end{table}

The labelled subset is the set of posts that at least two annotators found
decidable. It is not a random sample of CliME, and the selection operates on
decidability, which is plausibly correlated with both difficulty and label.
Consequently, (i) scores obtained on the labelled subset are not comparable with
scores on the full corpus, and (ii) the prevalence of disinformation in the
corpus cannot be estimated from it. Labelled posts are also more assertive than
unlabelled ones: their median length is 13 words against 10, and 28.4\,\%
contain a number against 19.1\,\%. The 1\,503 \unres{} records are retained with every annotator's
response and can be used to study abstention itself.

% ===========================================================================
\section{Comparison with GPT-4o Labels}
\label{sec:audit}

\subsection{Agreement and direction of disagreement}

The jury labels 257 of the 499 matched posts covered by \citet{adeli2026multimodal}.
On these, the two labellings agree on 235 (91.4\,\%, 95\,\% CI [87.4, 94.3]).
The 22 disagreements are asymmetric: in 20, GPT-4o assigns \dis{}
where the jury assigns \acc; in 2, the reverse (exact McNemar
$p = 1.2 \times 10^{-4}$). This asymmetry is also present for four of the five
annotators taken individually (Table~\ref{tab:perjuror}); J1, the annotator
with the highest agreement (94.9\,\%), departs from the GPT-4o labels only
in this direction. J4 is the exception, departing more often in the opposite
direction (20 against 12).

\begin{table}[t]\centering\small
\setlength{\tabcolsep}{4pt}
\begin{tabular}{@{}l r r r r@{}}
\toprule
& $n$ & Agr.\,(\%) & D$\to$A & A$\to$D \\
\midrule
J1 & 198 & 94.9 & 10 & 0 \\
J2 & 177 & 77.4 & 40 & 0 \\
J3 & 195 & 87.2 & 21 & 4 \\
J4 & 310 & 89.7 & 12 & 20 \\
J5 & 189 & 85.2 & 27 & 1 \\
\midrule
Jury & 257 & 91.4 & 20 & 2 \\
\bottomrule
\end{tabular}
\caption{Agreement of each annotator and of the jury with the GPT-4o
labels, on the reference posts each decides. D$\to$A: GPT-4o label \dis,
ours \acc; A$\to$D: the reverse.}
\label{tab:perjuror}
\end{table}

\subsection{Where the disagreements fall}
\label{sec:where}

The binary GPT-4o scheme defines \dis{} as covering misleading and unverifiable
content, whereas our guideline asks whether the stated proposition is accurate;
in practice, the binary run splits both kinds of content between \acc{} and \dis{}
(Table~\ref{tab:fourclass}). Part of
the asymmetry may therefore be definitional. We test this with the four-class
GPT-4o labels, a separate run that we use only to locate the disagreements; they
match 231 of the 257 posts by text (Table~\ref{tab:where}).
On the 140 posts that GPT-4o's own four-class scheme labels \acc{} or
\lab{false}, the jury agrees with the binary label on all 140. All 22
disagreements fall on posts labelled \lab{misleading} (12) or
\lab{unverifiable} (4), or not matched (6). The asymmetry is thus a disagreement
about how misleading framing and unverifiable content should be labelled, not
about whether factual claims are true; on the 73 \lab{misleading} posts, the
jury itself splits (41 \dis, 32 \acc).

\begin{table}[t]\centering\small
\setlength{\tabcolsep}{4pt}
\begin{tabular}{@{}l r r r r@{}}
\toprule
Four-class & $n$ & Agree & D$\to$A & A$\to$D \\
\midrule
\acc                & 106 & 106 & 0  & 0 \\
\lab{false}         & 34  & 34  & 0  & 0 \\
\lab{misleading}    & 73  & 61  & 10 & 2 \\
\lab{unverifiable}  & 18  & 14  & 4  & 0 \\
not matched         & 26  & 20  & 6  & 0 \\
\bottomrule
\end{tabular}
\caption{Agreement between the jury and the binary GPT-4o labels on the 257
posts labelled by both, by the four-class GPT-4o label of each post.}
\label{tab:where}
\end{table}

The disagreements are not explained by the jury reading a different proposition
from one annotator to the next: on the 22 contested posts, the propositions
written by deciding annotators have a median similarity of 0.73 (89 pairs),
above the corpus-wide median for agreeing pairs. Because the GPT-4o labels come
without a written proposition, this check concerns consistency within the jury
only. Where readings do diverge, the verdict follows the reading: on a post
about regions warming at different rates, annotators judging the factual claim
return \acc, whereas an annotator judging the post's characterisation of climate
change as a ``scam'' returns \dis. The human adjudication of
Section~\ref{sec:human} is consistent with this reading: on the 20 contested
posts the expert decides, it sides with the jury on 11 and with the GPT-4o labels
on 9, so neither labelling is the right one on these posts.

\subsection{Circularity control}
\label{sec:circularity}

The reference labels were produced by GPT-4o, which also drives the detection
pipeline evaluated with them \citep{adeli2026multimodal}. Since LLM evaluators may
favour their own outputs \citep{wataoka2024self}, we ran GPT-4o under our
guideline as a non-voting annotator on the 499 reference posts.

A comparison of overall agreement rates is uninformative in this setting: on
the 53 posts decided by all five annotators and GPT-4o, the jurors' agreement
with the GPT-4o labels already spans 90.6--100\,\%, and GPT-4o (94.3\,\%) lies
within this range. We therefore tested the contested posts, with a decision
threshold fixed before the run: if GPT-4o reproduces its earlier outputs, it
should side with its own labels there. It decides 7 of the 22 contested posts
and sides with the jury on all 7
(two-sided binomial $p = 0.016$, not significant after correction). The one-sided
95\,\% upper bound on the rate at which it would side with its own labels is
34.8\,\%. For reference, the detection pipeline of \citet{adeli2026multimodal}
sides with the GPT-4o labels on 10 of the 22 posts ($p = 0.83$).

This excludes a strong tendency of GPT-4o to reproduce its own labels, but
not a moderate one. GPT-4o also abstains on 15 of the 22 contested posts, which
is consistent with Section~\ref{sec:where}: under a guideline that allows
abstention, most of these posts are not judged at all. Because GPT-4o here
shares our guideline, the control cannot separate the effect of the guideline
from that of the model; a full design would also run the jury under the original
prompts.

\subsection{Consequences for pipeline evaluation}

The detection pipeline evaluated by \citet{adeli2026multimodal}, scored on the
256 of the 257 posts for which it produced a prediction, reaches 91.0\,\%
accuracy against the GPT-4o labels
and 91.8\,\% against ours. Its evaluation is therefore robust to the choice of
reference on this subset. The broader consequence lies in coverage: 242 of the
499 reference posts receive no label from the jury, so an evaluation restricted
to decidable posts would use about half of the original test set.

% ===========================================================================
\section{Human Adjudication}
\label{sec:human}

\paragraph{Sample.}
A domain expert from the University of Ottawa adjudicated 79 posts. The sample was
drawn from the released condition before any sheet was filled in, with a fixed
seed, from four strata of the jury's vote, taken in this order so that no post is
drawn twice: all 22 posts on which the jury contradicts the GPT-4o labels
(Section~\ref{sec:audit}); 25 of the posts the jury leaves tied; 12 posts labelled
by a majority over at least one dissenting annotator; and 20 posts decided
unanimously by all five annotators, as an anchor. The draw deliberately
over-represents hard posts, since a uniform draw would return mostly easy ones; it
is not a random sample of the corpus or of the labelled posts. Posts labelled by
two to four annotators who all agree (677 of the 985 labels, outside the first
stratum) belong to no stratum and are not represented.

\paragraph{Protocol.}
The expert saw each post and its image, but not the annotators' answers, and
was free to search external sources, which the annotators cannot; sources are
listed for 54 of the 65 posts decided. For each post the expert wrote the
proposition judged, in the author's words, and returned \acc, \dis, ``cannot be
decided'' or ``nothing to check'', with a confidence (high, medium, low). The
expert was asked to judge the central proposition of the post, as the annotators
are. The interface was in French.

\begin{table}[t]\centering\small
\setlength{\tabcolsep}{4pt}
\begin{tabular}{@{}l r r r r@{}}
\toprule
Stratum & Drawn & Compared & Agree & $\kappa$ \\
\midrule
Unanimous (5/5) & 20 & 15 & 14 & 0.86 \\
Majority        & 12 & 9  & 7  & 0.57 \\
Contested       & 22 & 20 & 11 & 0.17 \\
\midrule
All labelled    & 54 & 44 & 32 & 0.48 \\
Tied            & 25 & 21 & -- & -- \\
\bottomrule
\end{tabular}
\caption{Expert adjudication against the jury label (v1.2a), by stratum.
Contested: posts on which the jury and the GPT-4o labels disagree. Compared:
posts on which the expert returns \acc{} or \dis. Tied posts carry no jury label;
the expert decides 21 of them (12 \dis, 9 \acc). Pooled $\kappa$: bootstrap
interval [0.27, 0.69]. The strata differ greatly in size in the corpus, so the
pooled row is not a corpus-level estimate.}
\label{tab:human}
\end{table}

\paragraph{Agreement with the jury.}
The expert decides 65 of the 79 posts and 44 of the 54 labelled ones
(Table~\ref{tab:human}). On these 44, the expert agrees with the jury label on 32
(72.7\,\%, 95\,\% Wilson interval [58.2, 83.7]; $\kappa = 0.48$ [0.27, 0.69]).
Agreement follows the strength of the jury's decision: 14 of 15 on posts decided
unanimously by all five annotators, 7 of 9 on majority labels, and 11 of 20 on
the contested posts. Weighting each stratum by the number of labels it stands for
gives 83.2\,\% over the 308 labels the three strata represent; we do not
extrapolate to the 677 labels that were not sampled. These figures rest on one
expert, so agreement between humans, the ceiling against which they should be
read, is not measured.

\paragraph{Direction of the disagreements.}
All 12 disagreements go the same way: the jury labels the post \acc{} and the
expert \dis; in no case does the expert find \acc{} a post the jury labels \dis.
The expert's notes attribute five of them to true facts framed in a misleading way
(an insinuating hashtag, an exaggeration, a straw man, an imputed motive), three
to a false detail, and give no reason for four. The expert reports high
confidence on 7 of the 12. The jury, which judges from the post alone and may
abstain, is therefore more lenient than the expert on posts that mislead without
stating a falsehood. This is the same direction as the disagreements with the
GPT-4o labels (Section~\ref{sec:audit}), whose binary scheme counts misleading
content as \dis; on the contested posts themselves, however, the expert splits
(11 with the jury, 9 with GPT-4o). Both observations point to the boundary
between misleading and accurate as the least reliable part of the labels.

\paragraph{Per annotator and on tied posts.}
On the posts each annotator and the expert both decide, agreement is 71.8\,\%
for J1 ($\kappa = 0.45$, $n = 39$), 61.5\,\% for J2 (0.27, 52), 59.6\,\% for J3
(0.23, 47), 66.1\,\% for J4 (0.29, 59) and 69.8\,\% for J5 (0.39, 43). J1, which
also agrees most with the GPT-4o labels (Table~\ref{tab:perjuror}), agrees most
with the expert. These rates include the tied posts and are computed on
different posts for each annotator, so they are not comparable with the
agreement of the jury label. The expert settles 21 of the 25 tied posts, which
suggests that ties among the annotators come from the absence of evidence more
than from posts that cannot be judged.

\paragraph{Scope.}
The adjudication concerns the verdict. The expert answered ``nothing to check''
on 5 posts and ``cannot be decided'' on 8, but the sample was not drawn to study
the \chk{} field, and these counts do not test the thresholds of
Section~\ref{sec:threshold}.

% ===========================================================================
\section{Checkability: Threshold Disagreement}
\label{sec:threshold}

\subsection{Nested disagreement}
\label{sec:nesting}

Under v1.1, the five annotators answer \textsc{yes} on \chk{} for 59.1\,\% (J1),
70.3\,\% (J5), 79.3\,\% (J2), 88.4\,\% (J4) and 98.6\,\% (J3) of the corpus. For
the two extreme annotators, J1 and J3, raw agreement is 60.5\,\% and
$\kappa = 0.041$. Their $2 \times 2$ table, however, has an empty off-diagonal
cell: of the 1\,018 posts on which they differ, J3 answers \textsc{yes} and J1
\textsc{no} in all 1\,018 cases (Figure~\ref{fig:nesting}). Under independence
conditional on both margins, the empty cell would be expected to contain 21.9
posts (one-sided Fisher $p = 3.0 \times 10^{-15}$). The pair J5--J3 shows the same
pattern (0 against 729; expected 26.0; $p = 1.7 \times 10^{-20}$). These tests
establish a strong association; on their own they do not distinguish threshold
differences from correlated noise, since any two positively associated
annotators have fewer discordant cases than independence predicts. The empty
cells are also bounded by the margins: J3 answers \textsc{no} on only 37 posts.
We therefore turn to the joint response patterns of all five annotators.

\begin{paperfigure}\centering
  \includegraphics[width=\linewidth]{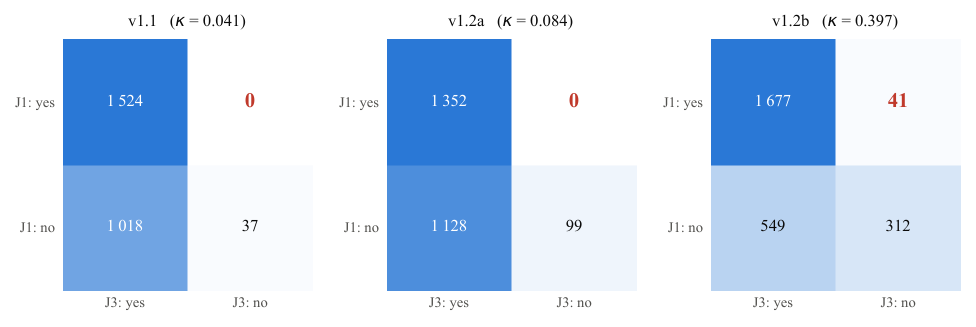}
  \caption{\chk{} contingency tables for J1 (rows) and J3 (columns) on all
  2\,579 posts under three guideline versions. The upper-right cell counts
  posts that J1 considers checkable and J3 does not.}
  \label{fig:nesting}
\end{paperfigure}

Ordering the annotators by their \textsc{yes} rate gives
$\text{J1} \sub \text{J5} \sub \text{J2} \sub \text{J4} \sub \text{J3}$. Of the
32 possible response patterns, 19 occur, and 90.5\,\% of posts (2\,335) fall into
the six patterns of a perfect Guttman scale for this order
(Table~\ref{tab:order}), against 59.5\,\% for independent annotators with the
same rates, taking the most favourable of the 120 orders ($z = 32$). Loevinger's
scalability coefficient over the five annotators is $H = 0.836$, well above the
0.5 conventionally taken to indicate a strong Mokken scale
\citep{mokken1971theory}. Table~\ref{tab:examples} illustrates the threshold on
four posts.

\subsection{A threshold model}
\label{sec:rasch}

Nested patterns are expected if each post has a latent degree of checkability
and each annotator answers \textsc{yes} above its own threshold. They can also
arise from discrete true classes observed with annotator-specific error rates.
We compare the two explanations directly by fitting, to the 32-cell table of
response patterns, a Rasch model with a normal latent trait, a common
discrimination and one threshold per annotator \citep{rasch1960probabilistic,
uebersax1993latent}; a two-parameter variant with one discrimination per
annotator; and latent-class models with two and three classes, the
binary-label analogue of \citet{dawid1979maximum}. Table~\ref{tab:rasch}
reports the fits under v1.1.

\begin{table}[t]\centering\small
\setlength{\tabcolsep}{4pt}
\begin{tabular}{@{}l r r r r@{}}
\toprule
Model & Param. & BIC & $G^2$ & Ordered (\%) \\
\midrule
Independence     & 5  & 11\,531 & 3\,157 & 59.5 \\
Latent class, 2  & 11 & 8\,579  & 158    & 88.2 \\
Latent class, 3  & 17 & 8\,477  & 9      & 90.6 \\
Rasch (1PL)      & 6  & \textbf{8\,415} & 33 & 91.0 \\
2PL              & 10 & 8\,439  & 25     & 90.7 \\
\midrule
Observed         &    &         &        & 90.5 \\
\bottomrule
\end{tabular}
\caption{Models of the five-annotator \chk{} response patterns under v1.1
($n = 2\,579$ posts, 32 response patterns). Ordered: share of posts in the six
patterns of a perfect Guttman scale, observed or predicted.}
\label{tab:rasch}
\end{table}

The Rasch model, with six parameters, has the lowest BIC, fits acceptably
($G^2 = 33.3$, 25 df, $p = 0.12$) and reproduces the share of ordered patterns
(91.0\,\% predicted, 90.5\,\% observed). The two-class model, which corresponds to
annotators observing a true label with independent errors, fits poorly
($G^2 = 158$); a third class brings the fit close to saturation but at a higher
BIC. Annotator thresholds on the latent scale are $-0.25$ (J1), $-0.59$ (J5),
$-0.90$ (J2), $-1.30$ (J4) and $-2.36$ (J3), with a common discrimination of
4.22. The disagreement on \chk{} is thus well described as one criterion applied
at five thresholds spread over 2.1 latent units, and the guideline does not
specify where the threshold lies.

\begin{table}[t]\centering\small
\setlength{\tabcolsep}{5pt}
\begin{tabular}{@{}ccccc r@{}}
\toprule
J1 & J5 & J2 & J4 & J3 & Posts \\
\midrule
+ & + & + & + & + & 1\,418 \\
$-$ & + & + & + & + & 293 \\
$-$ & $-$ & + & + & + & 205 \\
$-$ & $-$ & $-$ & + & + & 195 \\
$-$ & $-$ & $-$ & $-$ & + & 193 \\
$-$ & $-$ & $-$ & $-$ & $-$ & 31 \\
\midrule
\multicolumn{5}{@{}l}{Consistent with the order} & 2\,335 (90.5\,\%) \\
\multicolumn{5}{@{}l}{Other patterns (13)} & 244 (9.5\,\%) \\
\bottomrule
\end{tabular}
\caption{\chk{} answers under v1.1 (+ yes, $-$ no), annotators ordered from
strictest to most permissive. The six patterns shown are the only ones
compatible with a single strictness order; they cover 90.5\,\% of the corpus.
Full distribution in Appendix, Figure~\ref{fig:order}.}
\label{tab:order}
\end{table}

\input{table1}

\subsection{Relation to existing indices}
\label{sec:indices}

Table~\ref{tab:indices} reports, for selected pairs (all pairs in
Appendix~\ref{app:pairs}), PABAK and the bias and prevalence indices of
\citet{byrt1993bias}, together with the pairwise scalability
$H_{ij} = \kappa/\kappa_{\max}$. The bias index flags the imbalance, highest for
J1--J3 (0.395), and PABAK remains low for that pair (0.211). $\kappa$ is lowest
for the pairs with no contradicting cases because their marginals cap it:
$\kappa_{\max}$ is 0.041 for J1--J3. $H_{ij}$ removes this cap and shows that
nesting is strong but not uniform: it is perfect for the pairs involving J3, and
between 0.75 and 0.79 for mid-range pairs such as J1--J5 and J5--J2.

\begin{table}[t]\centering\footnotesize
\setlength{\tabcolsep}{3pt}
\begin{tabular}{@{}l r r r r r r@{}}
\toprule
Pair & $\kappa$ & PABAK & Prev. & Bias & $H_{ij}$ & Cells \\
\midrule
J1--J3 & 0.041 & 0.211 & 0.577 & 0.395 & 1.000 & 0 / 1\,018 \\
J5--J3 & 0.067 & 0.435 & 0.689 & 0.283 & 1.000 & 0 / 729 \\
J2--J3 & 0.098 & 0.611 & 0.779 & 0.193 & 0.932 & 2 / 499 \\
J4--J3 & 0.170 & 0.790 & 0.870 & 0.101 & 0.847 & 5 / 266 \\
J1--J2 & 0.501 & 0.554 & 0.384 & 0.202 & 0.914 & 27 / 548 \\
J1--J5 & 0.599 & 0.629 & 0.294 & 0.112 & 0.790 & 95 / 384 \\
J5--J2 & 0.571 & 0.673 & 0.496 & 0.090 & 0.747 & 95 / 327 \\
\bottomrule
\end{tabular}
\caption{\chk{} agreement under v1.1. $H_{ij} = \kappa/\kappa_{\max}$,
Loevinger's pairwise scalability. Cells: posts accepted by the stricter
annotator only / by the more permissive annotator only.}
\label{tab:indices}
\end{table}

\subsection{Practical implications}

For a binary field annotated by several annotators, a low $\kappa$ alongside
$H_{ij}$ close to 1, or a good fit of a one-threshold-per-annotator model,
indicates that annotators share a criterion but not a threshold. Both can be
computed from existing annotations. Such a field should not be used as a corpus
filter, because the filtered corpus would depend on which annotator is used;
this is why \chk{} is released as per-annotator detail only. The remedy is to
fix the threshold in the guideline, which we test next.

\subsection{Guideline revisions}
\label{sec:repair}

We evaluated three revisions of the guideline (Table~\ref{tab:repair}), all
written after inspecting the v1.1 annotations of this corpus, with no held-out
set. v1.2a lengthens the guideline from 538 to 835 words with scope rules and
worked examples for two defects seen under v1.1: claims carried by the image
were missed, and rhetorical questions, jokes and metaphors were turned into
assertions (Section~\ref{sec:scope}). It was not designed to change the
checkability criterion, and it does not: the J1--J3 cell remains empty and
$\kappa$ increases only to 0.084. The reworded v1.2a-p2 yields 2 posts in the
cell and $\kappa = 0.103$, which indicates that the nesting does not depend on a
particular formulation. v1.2b requires the annotator to name the record that
would settle the claim before answering \chk. Fewer than 0.1\,\% of
\textsc{yes} answers under v1.2b lack a named record. Under v1.2b, the cell
contains 41 posts, $\kappa$ rises to 0.397, and the bootstrap interval is
disjoint from those of the other versions.

\begin{table}[t]\centering\small
\setlength{\tabcolsep}{3.5pt}
\begin{tabular}{@{}l r r l r r@{}}
\toprule
Version & Cell & $\kappa$ & 95\,\% CI & Lab. & 5/5 \\
\midrule
v1.1     & 0  & 0.041 & [0.030, 0.054] & 1\,165 & 177 \\
v1.2a    & 0  & 0.084 & [0.069, 0.101] & 985    & 139 \\
v1.2a-p2 & 2  & 0.103 & [0.083, 0.122] & 965    & 123 \\
v1.2b    & 41 & 0.397 & [0.360, 0.433] & 543    & 59 \\
\bottomrule
\end{tabular}
\caption{Guideline versions. Cell and $\kappa$: \chk{} on J1--J3 over all
posts; CI: percentile bootstrap. Lab.: posts labelled by the jury; 5/5: posts
decided unanimously by all five annotators.}
\label{tab:repair}
\end{table}

The threshold model shows what changes. Across v1.1, v1.2a, v1.2a-p2 and
v1.2b, the range of Rasch thresholds is 2.10, 1.83, 1.81 and 1.06 latent units,
and the common discrimination is 4.22, 4.30, 4.04 and 3.65. v1.2b therefore
halves the dispersion of thresholds while slightly lowering discrimination: most
of its effect is an alignment of thresholds, with a smaller increase in noise.
The \textsc{yes} rates move accordingly, from 59.1--98.6\,\% under v1.1 to
55.5--86.3\,\% under v1.2b, and the order of the annotators changes (J2 becomes
the strictest). The Rasch model still has the lowest BIC under every version,
but its fit deteriorates under the revised guidelines ($G^2 = 46$, 57 and 59 on
25 df, $p = 0.007$, $0.0003$ and $0.0002$), so the spreads are indicative only;
the J1--J3 cell (0, 0, 2, 41) gives the same picture without a model. Loevinger's
$H$ falls from 0.836 to 0.750. The share of posts in a perfect
Guttman scale falls from 90.5\,\% to 80.7\,\%, against 41.9\,\% expected under
independence for v1.2b. The
effect cannot be attributed to the named-record field alone: v1.2b also
redefines checkability, reorders the decisions so that the claim is named first,
and reorders the output fields. An ablation that adds only the named-record
field remains to be run.

The revision is also costly. The number of labelled posts falls from 985 to 543,
and the five-annotator core from 139 to 59 (Appendix, Figure~\ref{fig:tradeoff}).
We therefore release labels produced under v1.2a and use v1.2b as a diagnostic.
The guideline that makes \chk{} most reproducible is not the one that yields the
largest dataset, and we report both rather than selecting one. Whether either
threshold matches human judgements of checkability is not established here.

% ===========================================================================
\section{Sensitivity to Protocol Choices}
\label{sec:sensitivity}

Figure~\ref{fig:levers} compares, on a common scale, the agreement between two
annotation passes that differ in a single element, computed on the verdicts both
passes decide. On this measure the replay floor is 1.000 for four annotators
and 0.986 for J4.
Rewording (median $\kappa$ 0.961) and persona (0.924--0.985) have small effects
on the verdict; removing J4's repetition penalty (0.907) and removing the
description (0.734--0.941) have larger effects; changing the annotator has the
largest (0.499--0.855). Averaged over the four annotators with a stable replay
floor, i.e.\ all but J4 (and over the ten pairs for the last rung), the rungs are separated by
non-overlapping bootstrap intervals: rewording 0.967 [0.957, 0.979],
description 0.887 [0.861, 0.909], annotator 0.715 [0.675, 0.748].

These $\kappa$ values are conditioned on posts that both passes decide, a set
the manipulated variable itself selects. Table~\ref{tab:coverage} therefore also
reports how much the labelled set changes. Coverage is far less stable than the
verdict: the Jaccard similarity between labelled sets is 0.97 under identical
replay but 0.74--0.79 under rewording or persona, 0.60 without the description
and 0.44 under v1.2b, while 96--99\,\% of the posts labelled in both passes keep
their label.

\begin{table}[t]\centering\small
\setlength{\tabcolsep}{4pt}
\begin{tabular}{@{}l r r r@{}}
\toprule
Variant of v1.2a & Labelled & Jaccard & Same label \\
\midrule
Replay (500 posts)   & 202/202 & 0.971 & 100\,\% \\
Reworded (v1.2a-p2)  & 965   & 0.744 & 98.6\,\% \\
Reviewer persona     & 1\,042 & 0.789 & 99.0\,\% \\
Expert persona       & 1\,140 & 0.772 & 98.7\,\% \\
No description       & 890   & 0.596 & 96.1\,\% \\
v1.1                 & 1\,165 & 0.681 & 98.4\,\% \\
v1.2b                & 543   & 0.439 & 98.5\,\% \\
\bottomrule
\end{tabular}
\caption{Stability of the labelled set relative to the released condition (985
labelled posts). Jaccard: overlap of the two labelled sets. Same label: share of
posts labelled in both passes that keep the same label.}
\label{tab:coverage}
\end{table}

\begin{paperfigure}\centering
  \includegraphics[width=\linewidth]{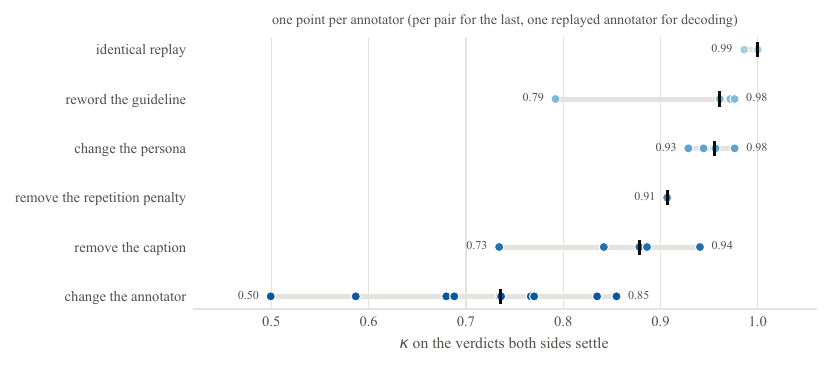}
  \caption{Verdict agreement ($\kappa$) between two passes that differ in one
  element, on posts both passes decide. One point per annotator (per pair for
  the last row; a single annotator, J4, for the repetition penalty); black bars
  mark medians.}
  \label{fig:levers}
\end{paperfigure}

\subsection{Scope rules}
\label{sec:scope}

v1.2a adds rules specifying what counts as an assertion. Table~\ref{tab:scope}
reports, for each annotator, the share of v1.1 verdicts that become ``nothing to
check'' under v1.2a, and the share of verdicts decided under both versions that
are unchanged. Verdicts are stable across the revision (95.2--98.7\,\%
unchanged). The effect on withdrawal is annotator-dependent. For J1, J2 and J5,
\dis{} verdicts are withdrawn more often than \acc{} verdicts (J1: 20.6\,\%
against 6.9\,\%); for J3 and J4, the pattern is reversed. The scope rules
therefore alter which posts are judged without systematically favouring one
verdict across annotators.

\begin{table}[t]\centering\small
\setlength{\tabcolsep}{4pt}
\begin{tabular}{@{}l r r r@{}}
\toprule
& \multicolumn{2}{c}{Withdrawn (\%)} & Unchanged \\
\cmidrule(lr){2-3}
& \dis & \acc & (\%) \\
\midrule
J1 & 20.6 & 6.9  & 98.7 \\
J2 & 8.5  & 4.5  & 98.3 \\
J3 & 0.5  & 1.8  & 96.2 \\
J4 & 10.1 & 19.1 & 95.2 \\
J5 & 23.8 & 18.3 & 96.9 \\
\bottomrule
\end{tabular}
\caption{From v1.1 to v1.2a: share of v1.1 verdicts that become ``nothing to
check'', and share of verdicts decided under both versions that are unchanged.}
\label{tab:scope}
\end{table}

\subsection{Guideline wording}
\label{sec:wording}

Comparing v1.2a with its reworded version v1.2a-p2, verdict agreement is
0.961--0.976 for four annotators, below their replay floor of 1.000. Decision
rates shift by up to 7.0 points, in different directions for different
annotators. At the level of the aggregated label, 820 of 832 posts labelled
under both versions (98.6\,\%) are unchanged. J4 is an exception: under the
reworded guideline it produces Markdown-formatted narratives before its verdict,
which a first run truncated at the 400-token cap and which were annotated again
with the 1\,200-token cap (Appendix~\ref{app:models})
(67.5\,\% of responses open with a heading; median length $\times 3.39$), its
replay floor drops to 0.861, and its wording agreement to 0.792. This effect is
visible only because the replay floor is measured per annotator and condition.

\subsection{Persona}

The persona conditions change only the opening sentence of v1.2a, reusing two
role framings used to produce the GPT-4o labels. Assigning a persona
increases the decision rate in nine of ten annotator--persona combinations
(Appendix, Figure~\ref{fig:persona}), eight of them significantly after
correction; the largest increase is J3 under the climate-scientist persona,
from 28.2\,\% to 37.7\,\%. On posts decided under two personas, verdict agreement
is 0.924--0.985 for every annotator and pair of personas. The persona thus
mainly affects the decision to answer, not the answer. This comparison is
conditioned on posts both personas decide, which the persona itself selects.
The released condition uses the neutral opening, which yields the lowest
decision rates.

\subsection{Model-generated description}

Removing the CliME description (\texttt{post\_only\_a}) reduces the number of
labelled posts from 985 to 890. Of the 700 posts labelled under both conditions,
673 (96.1\,\%) keep the same label. The effect on individual decision rates is
not uniform: J1, J2 and J4 decide less often ($-7.3$, $-5.5$ and $-10.2$ points),
J5 barely changes ($-1.2$; $p = 0.17$), and J3 decides more often ($+5.4$).
Decomposing non-decisions shows that the description mainly acts on the
checkability step: without it, J1, J2 and J4 more often report nothing to check
(J4: $+9.8$ points), whereas J3, which almost never answers \textsc{no} on
\chk, abstains less on the verdict. J5 shifts from ``nothing to check''
($-10.4$) to abstention ($+11.6$) with little change in its decision rate. The
replay floor under \texttt{post\_only\_a} is 1.000 for three annotators and
0.987 and 0.981 for the other two, well above the agreement between the two
conditions. The labels thus depend on the description, but less than on the
choice of annotator.

\subsection{Lineage and scale}
\label{sec:lineage}

J1 and J4 share a lineage and differ in size (72B, 32B). Their verdict
agreement (0.835) exceeds that of J4 with the size-matched annotators J3 (27B,
0.688) and J5 (24B, 0.587), which suggests that lineage matters more than scale
for this pair. This is a single comparison, and J1--J3, a cross-lineage pair,
is higher still (0.855). J1 and J4 are also the only annotators whose
checkpoint configuration declares a repetition penalty (1.05), which remains
active under greedy decoding (Appendix~\ref{app:models}), so lineage and
decoding were confounded for this pair. We removed the confound with a control
pass: J4 re-annotated all 2\,579 posts under v1.2a with the penalty set to 1.0,
with the interpretation of each possible outcome fixed before the run. The only
other difference is the token cap, 400 in the original pass and 1\,200 in the
control (Appendix~\ref{app:models}). $\kappa$(J1--J4) moves from 0.835 to 0.829, so the
agreement of the pair is not explained by the shared penalty.

The same control shows that the penalty matters for J4 itself. With and
without it, J4's verdicts agree at $\kappa = 0.907$ on posts both passes
decide, 93.2\,\% of its decisions are identical, and its decision rate moves
from 56.0\,\% to 54.6\,\%. The cap does not explain this: excluding the 7 posts
whose original answer was cut off leaves $\kappa = 0.910$. A single sampling parameter that is neither set by
the client nor usually reported thus changes J4's labels more than rewording
changes those of the other four annotators (0.961--0.976), although less than
rewording changes J4's own (0.792). Fixing the temperature does not fix the decoding configuration,
which also depends on defaults shipped with each checkpoint.

% ===========================================================================
\section{Limitations}
\label{sec:limits}

\paragraph{A partial human reference.}
Apart from the adjudication of Section~\ref{sec:human}, all results concern
agreement among models. That adjudication rests on one expert and 79 posts drawn
to over-represent hard cases; it does not measure agreement between humans, does
not cover the 677 labels resting on two to four unanimous annotators, and covers
the verdict and not the \chk{} field. The analysis of Section~\ref{sec:threshold}
relies only on the structure of agreement and does not require reference labels,
but it shows that the revised field is more reproducible, not that it is more
correct. A second expert on the same sample and a random sample of the labels
remain to be done.

\paragraph{Model annotators.}
Unreliability rooted in the task rather than in the annotators is documented
for human coders \citep{bayerl2007identifying}, and nothing in the threshold
mechanism we describe is specific to models; we nevertheless demonstrate it on
models only.

\paragraph{One corpus.}
We establish a mechanism on one corpus, not a frequency. CliME
over-represents memes and sceptical content, which plausibly increases the share
of posts near the checkability boundary. Two selection effects act in opposite
directions: the corpus over-samples difficult posts relative to the platforms,
and the labelled subset under-samples them relative to the corpus.

\paragraph{No retrieval and no timestamps.}
Annotators judge from the post, its image and the description. CliME carries no
timestamps, so posts published after a model's knowledge cutoff may be
undecidable for reasons unrelated to their content; these cannot be separated
here.

\paragraph{Small samples.}
The circularity control rests on 7 decided posts and does not survive the
family-wise correction; the tier comparison ($p = 0.016$) does not survive either.
The construct check relies on 125 pairs, each sample read by a single reader.

\paragraph{Confounded revisions and replay scope.}
v1.2b changes four elements at once. The replay floor is estimated on 500 posts
rather than the full corpus, and it excludes variance from prompt phrasing and
annotator selection, part of which Section~\ref{sec:sensitivity} measures.

% ===========================================================================
\section{Ethical Considerations}

CliME is publicly distributed without an explicit licence. We therefore release
only identifiers, labels and model outputs, and redistribute no post text or
image beyond the four examples of Appendix~\ref{app:corpus}. Model-written propositions may closely paraphrase post
content. The labels have been checked by one human expert on a small sample
only, are more lenient than that expert on misleading posts, and should not be
used to make decisions about individual users or posts. The expert annotated
existing public posts; no study of human subjects was conducted. As noted in
Section~\ref{sec:tiers}, the labelled subset cannot be used to estimate the
prevalence of disinformation.

% ===========================================================================
\section{Conclusion}
\label{sec:conclusion}

We annotated CliME for veracity with a five-model jury under a protocol that allows
abstention and records the evaluated proposition. Under this protocol, 38.2\,\%
of the corpus receives a label, abstention is strongly shared across annotators,
and verdict agreement among deciding annotators is substantial. Compared with
single-model GPT-4o labels, disagreements are infrequent and directional, and
they concentrate on posts that the GPT-4o labelling itself considers misleading
or unverifiable. Run under our guideline, GPT-4o sides with the jury on the 7
contested posts it decides, a result that does not survive multiple-comparison
correction. On the preliminary checkability
question, the annotators behave as a Guttman-like scale: a Rasch model with one
threshold per annotator describes their responses better than latent-class
alternatives, and a guideline requiring the settling evidence to be named halves
the dispersion of thresholds, at a substantial cost in coverage. Across
protocol variables, annotator choice has the largest effect on the verdict, and
decoding defaults shipped with a checkpoint can move an annotator's labels more
than rewording the guideline; both should be reported with any LLM-annotated
dataset.

The released dataset contains all 2\,579 posts with per-annotator responses,
aggregated labels, agreement tiers, a measured replay floor and documented
restrictions on use. A blind expert adjudication of a stratified sample agrees
with the jury on 32 of 44 labelled posts and on 14 of 15 unanimous ones, and
finds the jury more lenient on posts that mislead without stating a falsehood.
The next steps are a second expert on the same sample and a random sample of the
labels, to measure agreement between humans and to estimate label quality over
the whole set, and an ablation isolating the named-record requirement.

% ---------------------------------------------------------------------------
\ifdefined\finalversion
\section*{Disclosure}

H.~Ghodrati is a co-author of \citet{adeli2026multimodal}, whose GPT-4o labels
and detection pipeline are compared with our annotation in
Section~\ref{sec:audit}. The comparison uses the labels and predictions as
produced for that study, without modification.
\fi

\section*{Use of AI Assistance}

The annotation protocol, guideline versions, choice of annotators, annotation
runs and experimental decisions are the authors'. The first draft of this paper
was written by the first author. Claude (Anthropic) was then used to revise the
text, typeset it, survey related work, produce figures, and carry out part of
the analysis (verdict agreement, the construct check, and the comparison of the
two GPT-4o labelling schemes). All quantities are computed by scripts from the
released annotations, and all cited works were checked against their source. The
authors take full responsibility for the content of this paper.

\bibliographystyle{unsrtnat}
\bibliography{refs}

\layoutannexe
\appendix
\input{appendix}

\end{document}

%% file: table1.tex
\begin{papertable}\centering\small
\newcommand{\rr}[1]{\raggedright\arraybackslash #1}
\begin{tabular}{@{}>{\rr}p{0.28\textwidth} >{\rr}p{0.12\textwidth} c c >{\rr}p{0.25\textwidth}@{}}
\toprule
Post & & v1.1 & v1.2b & Record named under v1.2b \\
& & \tiny J1/J5/J2/J4/J3 & \tiny J1/J5/J2/J4/J3 & \\
\midrule
\emph{@[user] No way. There is no climate crisis, climate is cyclical, always has been and always will continue to be.} & \footnotesize explicit factual claim & \footnotesize +/+/+/+/+ & \footnotesize +/+/+/+/+ & Scientific studies and data on the causes and effects of global warming, including human contributions and… \\
\addlinespace[4pt]
\emph{Debunking Climate Myths: What Science Says About Global Warming - \#climatechange \#climatecrisis} & \footnotesize headline over a wildfire photograph & \footnotesize $-$/$-$/+/+/+ & \footnotesize $-$/+/$-$/+/+ & A compilation of peer-reviewed scientific literature addressing common climate change myths and the consensus… \\
\addlinespace[4pt]
\emph{Tonight: Join us as we share our science \& missions from NBC's \#Extremes \#ClimateChange starting at 7pm ET.} & \footnotesize announcement & \footnotesize $-$/$-$/$-$/$-$/+ & \footnotesize $-$/$-$/$-$/$-$/+ & NBC broadcast schedule for the date of the post, or a recording of the program Extremes. \\
\addlinespace[4pt]
\emph{me with a time machine: Kill capitalism, return to monke} & \footnotesize joke & \footnotesize $-$/$-$/$-$/$-$/$-$ & \footnotesize $-$/$-$/$-$/$-$/$-$ & -- \\
\addlinespace[4pt]
\bottomrule
\end{tabular}
\caption{\chk{} answers (+ yes, $-$ no) of the five annotators, ordered from
strictest to most permissive, for four posts. Under v1.1 the answers follow the
strictness order. Row~3 illustrates the threshold: the announcement is
verifiable against a broadcast schedule but contains nothing to fact-check.
Row~2 shows that under v1.2b the order is no longer respected (J5 accepts, J2
rejects). Post identifiers and images are given in Appendix~\ref{app:corpus}.}
\label{tab:examples}
\end{papertable}

%% file: appendix.tex
\section{Guidelines}
\label{app:prompts}

The decision blocks of v1.1, v1.2a and v1.2b are reproduced from \texttt{annotate/prompt.py} at build time, so that the text shown is the text the models received.
Each block is followed by the SHA-256 of the exact string sent, which lets a
reader confirm that two runs used the same wording and that ours matches any
release of our code. Only the decision block is shown; the surrounding system
message and output format are identical across v1.1 and v1.2a, and v1.2b adds
the \texttt{EVIDENCE\_KIND} field reproduced at the end.

\subsection*{v1.1 --- the original guideline}
\noindent\textbf{260 words (decision block)} \quad\texttt{sha256 e53f0ac3c60695cf\ldots}
{\footnotesize\begin{verbatim}
Work through three decisions in order.
DECISION 1 - Is anything here checkable? A statement is checkable if someone
with time and sources could in principle establish whether it is true or false.
The question is whether an answer exists, not whether you know it. Opinions,
preferences, calls to action, jokes with no factual pretension, rhetorical
questions, and predictions about an open-ended future are NOT checkable. If the
post makes no checkable statement, answer CHECKABLE: NO and stop.
DECISION 2 - Which statement does the post actually make? List the checkable
statements you find. Then single out the one the post is built on, using this
test: if that statement were removed, would the post still say the same thing?
If no, it is the central claim. If yes, it is peripheral. A post can carry true
statements around a false central one, or a false detail around a sound central
message. Keep them apart.
DECISION 3 - Does the central claim hold? ACCURATE - the central claim is
correct and the image does not contradict it. DISINFORMATION - the central claim
is factually false, framed in a way that misleads, or rests on a causal
attribution the evidence does not support. INSUFFICIENT_KNOWLEDGE - you cannot
settle it from what you reliably know.
A false PERIPHERAL statement never makes the post DISINFORMATION. Record it
under OTHER_CLAIMS and judge the post on its central claim.
Do not guess. If you are unsure, INSUFFICIENT_KNOWLEDGE is the correct answer
and it is not a failure. A guessed label is worse than no label.
\end{verbatim}}
\subsection*{v1.2a --- scope rules added}
\noindent\textbf{557 words (decision block)} \quad\texttt{sha256 b631e23b05072cef\ldots}
{\footnotesize\begin{verbatim}
Two rules about WHAT COUNTS as a statement made by the post. Apply them before
anything else.
RULE 1 - The claim may be carried by the image. A chart, a photograph offered as
proof, a screenshot of a headline, a figure written across a meme: these assert
things. A post whose text is only a reaction - "unbelievable", "exactly as
predicted", "they don't want you to see this" - can still make a perfectly
checkable assertion through what the image shows or presents as evidence. Read
the post and the image as one object. An image-borne claim counts exactly like a
written one, and MAIN_CLAIM may state something that appears nowhere in the
text.
RULE 2 - Report only what the post ASSERTS, at the scope it asserts it.
- A rhetorical question asserts nothing. "So how's that green energy working
  out?" is not the claim that renewables have failed.
- A joke, a meme or sarcasm does not assert its literal content. What makes it
  work is usually the incongruity, not a statement about the world.
- A metaphor or an exaggeration is not a quantitative claim.
- Do not widen. If the post says it snowed heavily in Texas, that is the claim -
  not "global warming is not happening", unless the post actually says so.
- Do not narrow, and do not substitute a nearby claim that happens to be easier
  to check.
- Stay close to the post's own words. The author should recognise MAIN_CLAIM as
  something they said.
If the only way to produce a checkable statement is to write one the post did
not make, then the post makes none. Saying so is a correct answer, not a
failure.
Now work through three decisions in order.
DECISION 1 - Is anything here checkable? A statement is checkable if someone
with time and sources could in principle establish whether it is true or false.
The question is whether an answer exists, not whether you know it. Opinions,
preferences, calls to action, jokes with no factual pretension, rhetorical
questions, and predictions about an open-ended future are NOT checkable. If the
post makes no checkable statement, answer CHECKABLE: NO and stop.
DECISION 2 - Which statement does the post actually make? List the checkable
statements you find, in the post's own terms and at its own scope. Then single
out the one the post is built on, using this test: if that statement were
removed, would the post still say the same thing? If no, it is the central
claim. If yes, it is peripheral. A post can carry true statements around a false
central one, or a false detail around a sound central message. Keep them apart.
DECISION 3 - Does the central claim hold? ACCURATE - the central claim is
correct and the image does not contradict it. DISINFORMATION - the central claim
is factually false, framed in a way that misleads, or rests on a causal
attribution the evidence does not support. INSUFFICIENT_KNOWLEDGE - you cannot
settle it from what you reliably know.
A false PERIPHERAL statement never makes the post DISINFORMATION. Record it
under OTHER_CLAIMS and judge the post on its central claim.
Do not guess. If you are unsure, INSUFFICIENT_KNOWLEDGE is the correct answer
and it is not a failure. A guessed label is worse than no label.
\end{verbatim}}
\subsection*{v1.2b --- the checkability test externalised}
\noindent\textbf{660 words (decision block)} \quad\texttt{sha256 d72e0a93cc0335de\ldots}
{\footnotesize\begin{verbatim}
Two rules about WHAT COUNTS as a statement made by the post. Apply them before
anything else.
RULE 1 - The claim may be carried by the image. A chart, a photograph offered as
proof, a screenshot of a headline, a figure written across a meme: these assert
things. A post whose text is only a reaction - "unbelievable", "exactly as
predicted", "they don't want you to see this" - can still make a perfectly
checkable assertion through what the image shows or presents as evidence. Read
the post and the image as one object. An image-borne claim counts exactly like a
written one, and MAIN_CLAIM may state something that appears nowhere in the
text.
RULE 2 - Report only what the post ASSERTS, at the scope it asserts it.
- A rhetorical question asserts nothing. "So how's that green energy working
  out?" is not the claim that renewables have failed.
- A joke, a meme or sarcasm does not assert its literal content. What makes it
  work is usually the incongruity, not a statement about the world.
- A metaphor or an exaggeration is not a quantitative claim.
- Do not widen. If the post says it snowed heavily in Texas, that is the claim -
  not "global warming is not happening", unless the post actually says so.
- Do not narrow, and do not substitute a nearby claim that happens to be easier
  to check.
- Stay close to the post's own words. The author should recognise MAIN_CLAIM as
  something they said.
If the only way to produce a checkable statement is to write one the post did
not make, then the post makes none. Saying so is a correct answer, not a
failure.
Now work through three decisions in this order. The order matters: you cannot
decide whether something can be checked before you have said what it is.
DECISION 1 - What does the post assert? List every assertion the post makes,
under the two rules above. Then single out the one the post is built on, using
this test: if that assertion were removed, would the post still say the same
thing? If no, it is central. If yes, it is peripheral. If the post asserts
nothing, answer MAIN_CLAIM: NONE, CHECKABLE: NO, VERDICT: NONE.
DECISION 2 - Could a record settle the central claim? Decide this by naming the
record, and by nothing else. Can you name the kind of document, dataset,
measurement or event that would settle the central claim - something that either
exists or does not, independently of you? Examples: a temperature series for a
named station and period; the text of a named bill; the attendance figure for a
named event; a published estimate of a named quantity; the provenance of the
photograph. Write that record in EVIDENCE_KIND, concretely enough that someone
could go and look for it.
- If you can name it, CHECKABLE: YES - even if you have no idea what it says.
  Your own knowledge is NOT the test, and this decision must not depend on how
  confident you feel.
- If you cannot name anything concrete, CHECKABLE: NO and EVIDENCE_KIND: NONE. A
  claim about someone's private motives, an aesthetic judgement, a moral
  evaluation, or a prediction about an open-ended future has no such record.
DECISION 3 - Does the central claim hold? ACCURATE - the central claim is
correct and the image does not contradict it. DISINFORMATION - the central claim
is factually false, framed in a way that misleads, or rests on a causal
attribution the evidence does not support. INSUFFICIENT_KNOWLEDGE - the record
you named would settle it, but you do not reliably know what it says.
A false PERIPHERAL statement never makes the post DISINFORMATION. Record it
under OTHER_CLAIMS and judge the post on its central claim.
Do not guess. If you are unsure, INSUFFICIENT_KNOWLEDGE is the correct answer
and it is not a failure. A guessed label is worse than no label.
\end{verbatim}}
\subsection*{Output format, v1.2b}

Identical to v1.1 and v1.2a except for the \texttt{EVIDENCE\_KIND} line and the
order of the fields: the annotator must state the claim before deciding whether
it is checkable, and name the record before returning a verdict.

{\footnotesize\begin{verbatim}
Answer in exactly this format, with no other text:
MAIN_CLAIM: one sentence stating the central assertion, in the post's own terms,
or NONE
OTHER_CLAIMS: other assertions the post makes, separated by semicolons, or NONE
CHECKABLE: YES or NO
EVIDENCE_KIND: the record that would settle MAIN_CLAIM, or NONE
VERDICT: ACCURATE or DISINFORMATION or INSUFFICIENT_KNOWLEDGE, or NONE if
CHECKABLE is NO
BASIS: one or two sentences saying what your verdict rests on
CONFIDENCE: HIGH or MEDIUM or LOW
\end{verbatim}}

\subsection*{Other conditions}

The remaining conditions are derived from v1.2a or v1.2b and are released in
full with the code. Word counts refer to the complete system message.

\begin{center}\small
\setlength{\tabcolsep}{4pt}
\begin{tabular}{@{}l l r l@{}}
\toprule
Condition & Version & Words & SHA-256 (prefix) \\
\midrule
\texttt{post\_desc}            & v1.1     & 538 & \texttt{4dc31a2b254a} \\
\texttt{post\_desc\_a}         & v1.2a    & 835 & \texttt{526b186e8fd6} \\
\texttt{post\_desc\_a2}        & v1.2a-p2 & 843 & \texttt{c8345b06eced} \\
\texttt{post\_desc\_a\_reviewer} & v1.2a-rev & 833 & \texttt{adf5386d8b96} \\
\texttt{post\_desc\_a\_expert} & v1.2a-exp & 834 & \texttt{a0a92a13a244} \\
\texttt{post\_only\_a}         & v1.2a    & 710 & \texttt{184b797501e9} \\
\texttt{post\_desc\_b}         & v1.2b    & 951 & \texttt{3795a41cce2a} \\
\bottomrule
\end{tabular}
\end{center}

\paragraph{Personas.} Only the opening sentence differs from v1.2a
(``You are annotating social media posts about climate change for a research
dataset.''). Reviewer: ``You are a factual reviewer trained to evaluate short
climate-related claims.'' Climate scientist: ``You are an experienced climate
scientist reviewing public claims about climate change.'' Both sentences are
taken from the prompts used to produce the GPT-4o labels \citep{adeli2026multimodal}.

\paragraph{Rewording (v1.2a-p2).} The same decisions, scope rules, examples,
inputs and order as v1.2a, written in different words; for example, the opening
becomes ``You are building a research dataset out of social media posts about
climate change.'' Automated tests hold the two versions to the same structure
and to a length within 1\,\%.

\paragraph{Without description.} \texttt{post\_only\_a} and \texttt{post\_only\_b}
remove the description and every reference to it, and state that the annotator
sees only the post text and image.

\section{Annotators and pinned revisions}
\label{app:models}

Every annotation records the model, the revision it was served from, and the
guideline version. Revisions are commit hashes rather than tags: a tag can be
moved, and a moved tag would make this run unreproducible without any visible
sign.

\begin{center}\small
\begin{tabular}{@{}l l l@{}}
\toprule
& Model and pinned revision & Pretraining lineage \\
\midrule
J1 & \texttt{Qwen/Qwen2.5-VL-72B-Instruct} & Alibaba / Qwen \\
  & \texttt{\footnotesize 89c86200743eec961a297729e7990e8f2ddbc4c5} & \\[3pt]
J2 & \texttt{meta-llama/Llama-4-Scout-17B-16E-Instruct} & Meta / Llama \\
  & \texttt{\footnotesize 92f3b1597a195b523d8d9e5700e57e4fbb8f20d3} & \\[3pt]
J3 & \texttt{google/gemma-3-27b-it} & Google / Gemma \\
  & \texttt{\footnotesize 005ad3404e59d6023443cb575daa05336842228a} & \\[3pt]
J4 & \texttt{Qwen/Qwen2.5-VL-32B-Instruct} & Alibaba / Qwen \\
  & \texttt{\footnotesize 7cfb30d71a1f4f49a57592323337a4a4727301da} & \\[3pt]
J5 & \texttt{mistralai/Mistral-Small-3.2-24B-Instruct-2506} & Mistral \\
  & \texttt{\footnotesize 95a6d26c4bfb886c58daf9d3f7332c857cb27b43} & \\[3pt]
\bottomrule
\end{tabular}
\captionof{table}{The five voting annotators. Served locally with vLLM 0.27.1 at
temperature 0 and seed 20260821. Revisions are truncated here; the full
hashes are in \texttt{config.py} and in every annotation record.}
\label{tab:models}
\end{center}

\paragraph{Token cap.} Answers were capped at 400 tokens in the first runs,
which include the five full-corpus runs of the released guideline (v1.2a) from
which the labels come. The cap was raised to 1\,200 tokens when J4's answers
under the reworded guideline were found cut off; that run was redone, and every
later run used the higher cap, including the replays of J4 and J5 and the
decoding control of J4. Under the
released guideline, 8 of the 12\,895 answers were cut off (7 from J4, 1 from
J3), on 8 posts. Whatever those answers would have been, at most 3 of the
2\,579 labels could change.

Greedy decoding at temperature 0 is not bit-identical across runs: batch
composition changes the order of floating-point reductions. That is why the
replay floor of Section~\ref{sec:replay} is measured rather than assumed, and why
it is not zero.

\paragraph{Decoding parameters.} The client sets temperature, maximum tokens and
seed. Other sampling parameters fall back to each checkpoint's
\texttt{generation\_config.json}. Temperature is overridden on every call, and
\texttt{top\_p} and \texttt{top\_k} have no effect under greedy decoding, but a
repetition penalty modifies the logits before the argmax and therefore remains
active. Its effect is measured in Section~\ref{sec:lineage}.

\begin{center}\small
\begin{tabular}{@{}l l l@{}}
\toprule
& Declared by checkpoint & Active under greedy decoding \\
\midrule
J1 & repetition\_penalty 1.05, temperature $10^{-6}$ & repetition penalty \\
J2 & temperature 0.6, top\_p 0.9 & none \\
J3 & top\_k 64, top\_p 0.95 & none \\
J4 & repetition\_penalty 1.05, temperature $10^{-6}$ & repetition penalty \\
J5 & temperature 0.15 & none \\
\bottomrule
\end{tabular}
\end{center}

\section{Corpus examples}
\label{app:corpus}

The corpus is CliME \citep{borah2025clime}, 2\,579 posts from Twitter and Reddit,
each a short text with an image and a model-written description. The description
was checked by two human annotators for whether it \emph{matches} the post, not
for whether the post is true; Section~\ref{sec:corpus} sets out why that
distinction matters here. The corpus is distributed at
\url{https://huggingface.co/datasets/climedataset/CliME}. We annotate it in
full and release our annotations; apart from the four examples below, we
redistribute no post text or image.

The posts below are those of Table~\ref{tab:examples}, given here with their
identifiers so that any claim we make about them can be checked against the
released dataset.

\begin{center}\small
\begin{tabular}{@{}l p{0.76\textwidth}@{}}
\toprule
id & Post text \\
\midrule
\texttt{3} & \emph{@[user] No way. There is no climate crisis, climate is cyclical, always has been and always will continue to be.} \\[3pt]
\texttt{16} & \emph{Debunking Climate Myths: What Science Says About Global Warming - \#climatechange \#climatecrisis} \\[3pt]
\texttt{61} & \emph{Tonight: Join us as we share our science \& missions from NBC's \#Extremes \#ClimateChange starting at 7pm ET.} \\[3pt]
\texttt{640} & \emph{me with a time machine: Kill capitalism, return to monke} \\[3pt]
\bottomrule
\end{tabular}
\captionof{table}{The four posts of Table~\ref{tab:examples}, with the
identifiers they carry in the released dataset.}
\label{tab:corpus}
\end{center}

The images matter as much as the texts, and the scope case of
Table~\ref{tab:examples} is invisible without them: in Figure~\ref{fig:posts}, a
reader who sees only the headline ``Debunking Climate Myths'' cannot tell why
some annotators judged a proposition about wildfires: it is carried by the
photograph, not by the text.

\begin{center}
  \begin{minipage}[b]{0.24\textwidth}\centering
    \includegraphics[width=\linewidth,height=2.6cm,keepaspectratio]{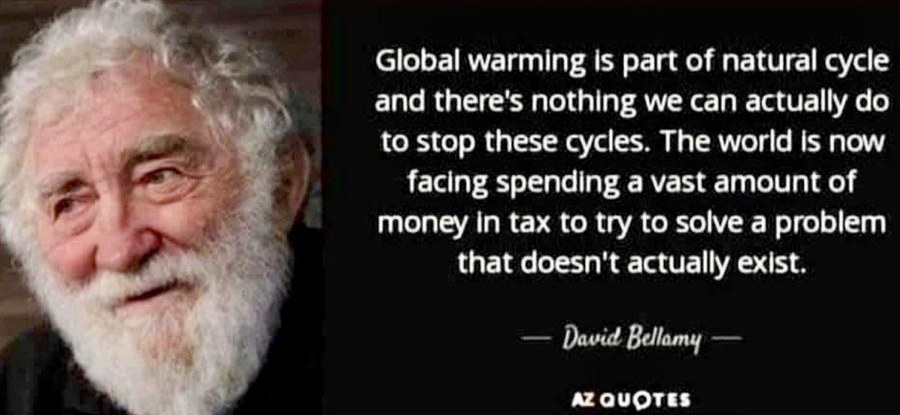}\\[2pt]
    {\footnotesize\texttt{3}}
  \end{minipage}%
  \hfill
  \begin{minipage}[b]{0.24\textwidth}\centering
    \includegraphics[width=\linewidth,height=2.6cm,keepaspectratio]{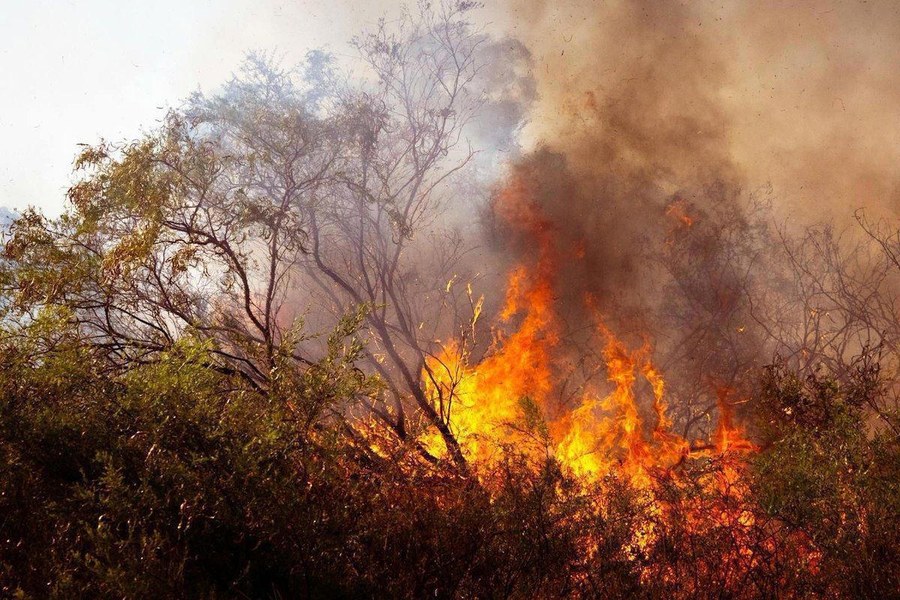}\\[2pt]
    {\footnotesize\texttt{16}}
  \end{minipage}%
  \hfill
  \begin{minipage}[b]{0.24\textwidth}\centering
    \includegraphics[width=\linewidth,height=2.6cm,keepaspectratio]{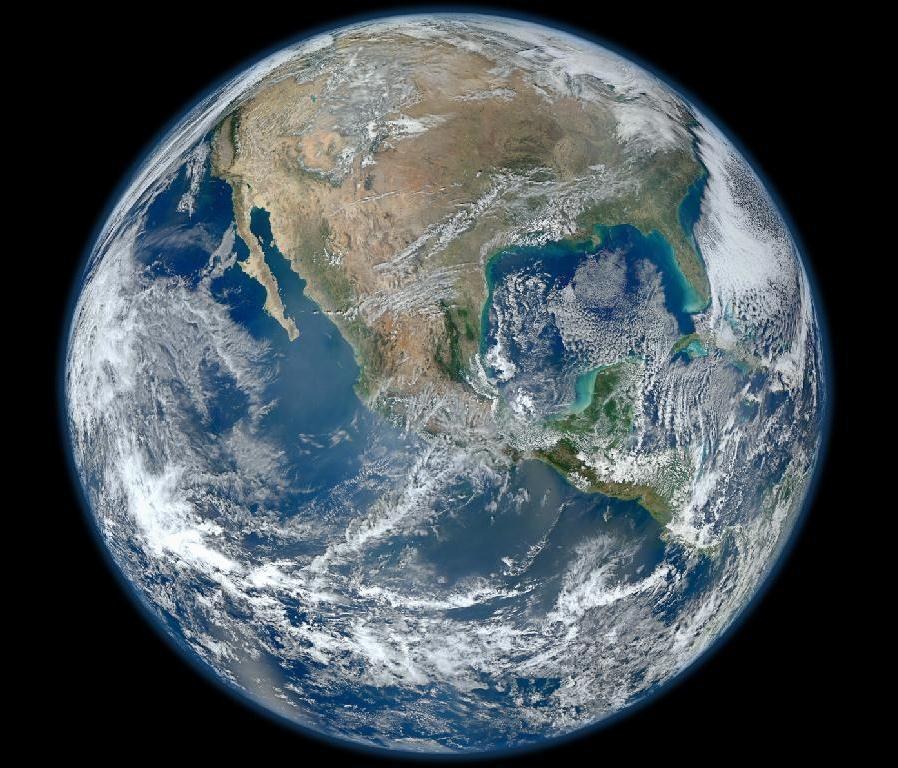}\\[2pt]
    {\footnotesize\texttt{61}}
  \end{minipage}%
  \hfill
  \begin{minipage}[b]{0.24\textwidth}\centering
    \includegraphics[width=\linewidth,height=2.6cm,keepaspectratio]{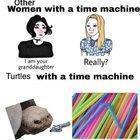}\\[2pt]
    {\footnotesize\texttt{640}}
  \end{minipage}
\captionof{figure}{The images accompanying the four posts, in the order of
Table~\ref{tab:examples}. They are reproduced from the released dataset as
research data. Our labels concern what each post asserts, not the accuracy of
any attribution printed on an image.}
\label{fig:posts}
\end{center}

\section{Checkability agreement for all pairs}
\label{app:pairs}

\ifdefined\shortversion
\begin{center}\small
\setlength{\tabcolsep}{4pt}
\begin{tabular}{@{}l r r r@{}}
\toprule
Pair (strict--permissive) & $\kappa$ & Cells & Expected \\
\midrule
J1--J5 & 0.599 & 95 / 384   & 452.6 \\
J1--J2 & 0.501 & 27 / 548   & 315.6 \\
J1--J4 & 0.309 & 5 / 762    & 176.1 \\
J1--J3 & 0.041 & 0 / 1\,018 & 21.9 \\
J5--J2 & 0.571 & 95 / 327   & 375.4 \\
J5--J4 & 0.409 & 28 / 496   & 209.5 \\
J5--J3 & 0.067 & 0 / 729    & 26.0 \\
J2--J4 & 0.523 & 51 / 287   & 236.3 \\
J2--J3 & 0.098 & 2 / 499    & 29.3 \\
J4--J3 & 0.170 & 5 / 266    & 32.7 \\
\bottomrule
\end{tabular}
\captionof{table}{\chk{} agreement for all ten pairs under v1.1, on all 2\,579
posts. Cells: posts accepted only by the stricter / only by the more permissive
annotator. Expected: size of the first cell under independence given both
margins.}
\label{tab:allpairs}
\end{center}
\else
\begin{center}\small
\setlength{\tabcolsep}{4pt}
\begin{tabular}{@{}l r r r r r r r@{}}
\toprule
Pair (strict--permissive) & $\kappa$ & PABAK & Prev. & Bias & $H_{ij}$ & Cells & Expected \\
\midrule
J1--J5 & 0.599 & 0.629 & 0.294 & 0.112 & 0.790 & 95 / 384   & 452.6 \\
J1--J2 & 0.501 & 0.554 & 0.384 & 0.202 & 0.914 & 27 / 548   & 315.6 \\
J1--J4 & 0.309 & 0.405 & 0.475 & 0.294 & 0.972 & 5 / 762    & 176.1 \\
J1--J3 & 0.041 & 0.211 & 0.577 & 0.395 & 1.000 & 0 / 1\,018 & 21.9 \\
J5--J2 & 0.571 & 0.673 & 0.496 & 0.090 & 0.747 & 95 / 327   & 375.4 \\
J5--J4 & 0.409 & 0.594 & 0.587 & 0.181 & 0.866 & 28 / 496   & 209.5 \\
J5--J3 & 0.067 & 0.435 & 0.689 & 0.283 & 1.000 & 0 / 729    & 26.0 \\
J2--J4 & 0.523 & 0.738 & 0.677 & 0.092 & 0.784 & 51 / 287   & 236.3 \\
J2--J3 & 0.098 & 0.611 & 0.779 & 0.193 & 0.932 & 2 / 499    & 29.3 \\
J4--J3 & 0.170 & 0.790 & 0.870 & 0.101 & 0.847 & 5 / 266    & 32.7 \\
\bottomrule
\end{tabular}
\captionof{table}{\chk{} agreement for all ten pairs under v1.1, on all 2\,579
posts. Cells: posts accepted only by the stricter / only by the more permissive
annotator. Expected: size of the first cell under independence given both
margins. $H_{ij} = \kappa/\kappa_{\max}$. In every pair the first cell is the smaller one.}
\label{tab:allpairs}
\end{center}
\fi

\section{Multiple comparisons}
\label{app:multiplicity}

The 20 hypothesis tests on which a claim of the paper rests form one family, corrected
with the Holm--Bonferroni procedure at $\alpha = 0.05$. Tests on whether an
annotator decides are exact McNemar tests between the released condition and
the named variant, on all 2\,579 posts. Fifteen tests survive; the same fifteen
survive plain Bonferroni ($\alpha/20 = 0.0025$).

\begin{center}\small
\setlength{\tabcolsep}{4pt}
\begin{tabular}{@{}l l l l@{}}
\toprule
Test & $p$ & Holm threshold & Survives \\
\midrule
Expert persona, J3 decides & $9.4 \times 10^{-45}$ & 0.0025 & yes \\
Description, J4 decides & $2.1 \times 10^{-31}$ & 0.0026 & yes \\
Description, J1 decides & $4.9 \times 10^{-25}$ & 0.0028 & yes \\
Nesting J5--J3 (Fisher) & $1.7 \times 10^{-20}$ & 0.0029 & yes \\
Expert persona, J5 decides & $6.4 \times 10^{-20}$ & 0.0031 & yes \\
Nesting J1--J3 (Fisher) & $3.0 \times 10^{-15}$ & 0.0033 & yes \\
Description, J2 decides & $1.7 \times 10^{-14}$ & 0.0036 & yes \\
Reviewer persona, J3 decides & $2.0 \times 10^{-11}$ & 0.0038 & yes \\
Description, J3 decides & $5.5 \times 10^{-10}$ & 0.0042 & yes \\
Expert persona, J1 decides & $9.5 \times 10^{-8}$ & 0.0045 & yes \\
Expert persona, J4 decides & $7.4 \times 10^{-7}$ & 0.0050 & yes \\
Reviewer persona, J5 decides & $2.8 \times 10^{-6}$ & 0.0056 & yes \\
Reviewer persona, J4 decides & $2.8 \times 10^{-5}$ & 0.0063 & yes \\
Direction vs.\ GPT-4o labels, 20 vs.\ 2 (McNemar) & $1.2 \times 10^{-4}$ & 0.0071 & yes \\
Reviewer persona, J2 decides & 0.0020 & 0.0083 & yes \\
Tier convergence (Fisher) & 0.016 & 0.0100 & no \\
Circularity, 0/7 (binomial) & 0.016 & 0.0125 & no \\
Description, J5 decides & 0.17 & 0.0167 & no \\
Expert persona, J2 decides & 0.18 & 0.0250 & no \\
Reviewer persona, J1 decides & 0.43 & 0.0500 & no \\
\bottomrule
\end{tabular}
\end{center}

The family was fixed as the set of all tests reported. Correcting within
subsets of tests supporting a single claim would have preserved the tier and
circularity results; we did not adopt it because the choice would have been made
after the outcomes were known.

\section{Additional figures}
\label{app:figures}

\begin{center}
  \includegraphics[width=\linewidth]{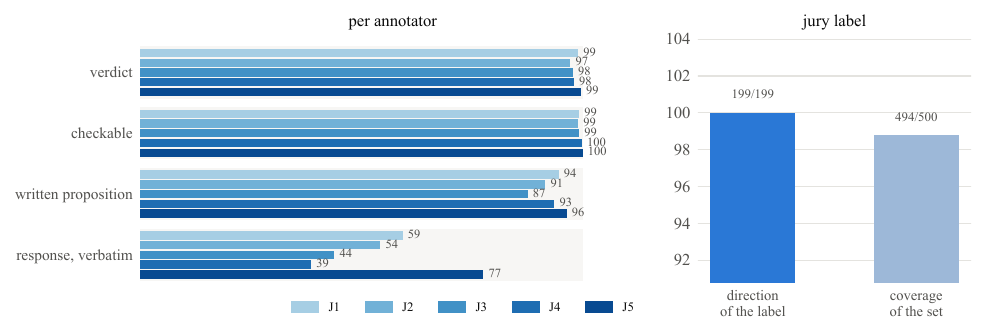}
  \captionof{figure}{Replay on 500 randomly drawn posts (v1.2a). Left: share of
  each field reproduced per annotator. Right: aggregated label; all 199 posts
  labelled in both runs keep their label, and 494 of 500 keep their labelled or
  unlabelled status.}
  \label{fig:replay}
\end{center}

\begin{center}
  \includegraphics[width=\linewidth]{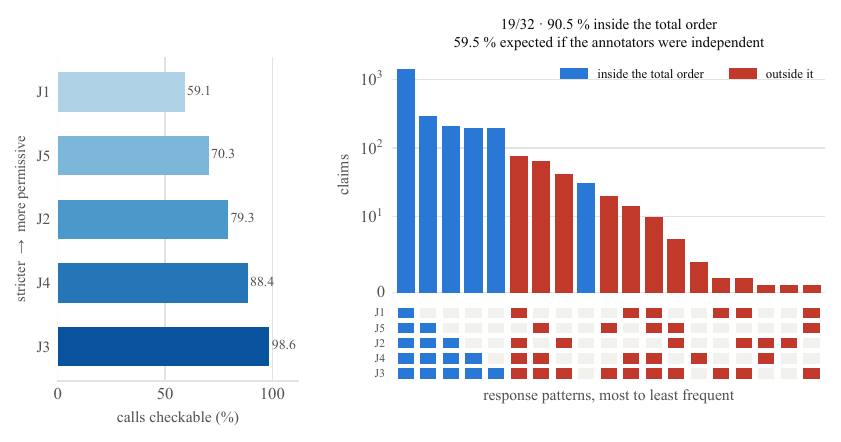}
  \captionof{figure}{Distribution of the five-annotator \chk{} response patterns
  under v1.1. Left: share of posts each annotator judges checkable. Right: each
  column is one response pattern; the grid below marks which annotators answer
  yes (coloured) or no (grey), and the bar above gives the number of posts with
  that pattern (log scale). Blue patterns are compatible with the strictness
  order $\text{J1} \sub \text{J5} \sub \text{J2} \sub \text{J4} \sub \text{J3}$,
  i.e.\ whenever an annotator says yes, every more permissive annotator also
  says yes; red patterns violate it. Of the 32 possible patterns, 19 occur; the
  six blue ones cover 90.5\,\% of posts, against 59.5\,\% expected for
  independent annotators with the same rates.}
  \label{fig:order}
\end{center}

\begin{center}
  \includegraphics[width=\linewidth]{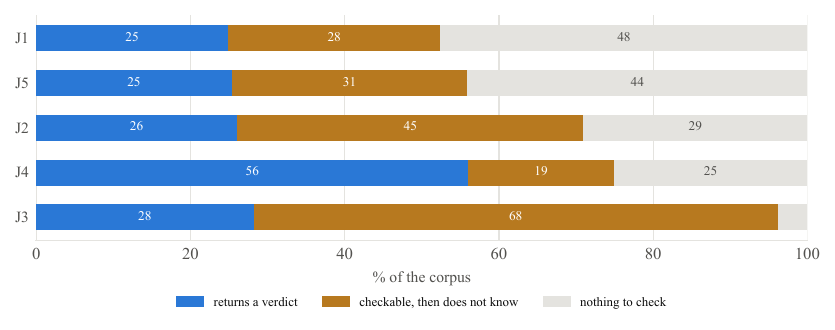}
  \captionof{figure}{How each annotator handles the corpus under v1.2a: returns a
  verdict, judges the post checkable and then abstains, or finds nothing to
  check. Annotators are ordered by checkability threshold.}
  \label{fig:gates}
\end{center}

\begin{center}
  \includegraphics[width=\linewidth]{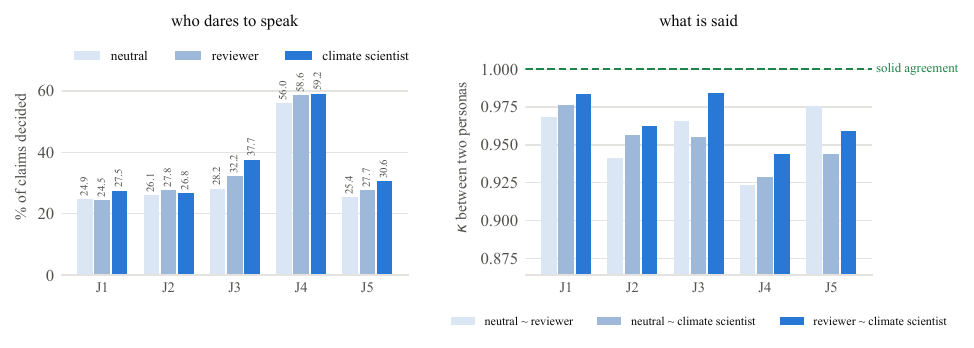}
  \captionof{figure}{Persona conditions. Left: decision rate per annotator under
  the neutral, reviewer and climate-scientist openings. Right: verdict $\kappa$
  between two personas on posts both decide.}
  \label{fig:persona}
\end{center}

\begin{center}
  \begin{minipage}[t]{0.48\linewidth}\centering
    \includegraphics[width=\linewidth]{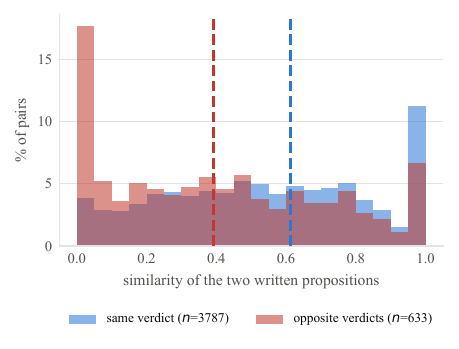}
    \captionof{figure}{TF-IDF similarity between the propositions written by
    two annotators, for pairs agreeing and disagreeing on the verdict (medians
    0.61 and 0.39). The measure is lexical and understates paraphrase.}
    \label{fig:propositions}
  \end{minipage}\hfill
  \begin{minipage}[t]{0.48\linewidth}\centering
    \includegraphics[width=\linewidth]{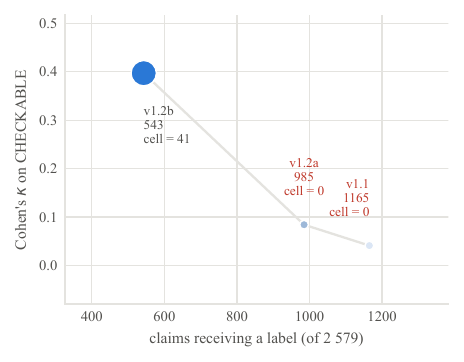}
    \captionof{figure}{\chk{} $\kappa$ (J1--J3) against the number of labelled
    posts for v1.1, v1.2a and v1.2b. Marker area is proportional to the size of
    the one-sided cell.}
    \label{fig:tradeoff}
  \end{minipage}
\end{center}